\documentclass[12pt, journal, onecolumn]{article}

\PassOptionsToPackage{sort&compress}{natbib}
\usepackage{JAMIA}

\usepackage{fancyhdr}
\AtBeginDocument{%
  \fancypagestyle{plain}{\fancyhf{}\fancyfoot[C]{\thepage}}%
  \pagestyle{plain}%
}

\usepackage{tikz}
\usepackage{xcolor}
\definecolor{mygreen}{HTML}{1a9988}
\definecolor{myorange}{HTML}{b45f06}
\definecolor{mypurple}{HTML}{674ea7}
\definecolor{myblue}{HTML}{4a86e8}
\newcommand{\badge}[2][myblue]{%
  \tikz[baseline=(char.base)]{%
    \node[shape=circle, fill=#1, text=white, font=\bfseries\footnotesize, inner sep=1.2pt, minimum size=1.3em] (char) {#2};%
  }%
}

\usepackage{setspace}
\usepackage{etoolbox}
\AtBeginEnvironment{table}{\singlespacing}\AtBeginEnvironment{table*}{\singlespacing}
\AtBeginEnvironment{figure}{\singlespacing}\AtBeginEnvironment{figure*}{\singlespacing}
\usepackage{booktabs}
\usepackage{multirow}

\usepackage[table,xcdraw]{xcolor}
\usepackage{colortbl}
\usepackage{adjustbox}

\usepackage{url}

\usepackage{cuted}
\usepackage{amsmath}
\usepackage{amssymb}

\usepackage{hyperref}

\usepackage{tabularx}
\setcitestyle{numbers,square}
\usepackage{appendix}

\usepackage{caption}
\title{TACTdiff: Type-Aware Conditional Temporal Diffusion for Synthetic Clinical Data}

\author{Nazia Nafis\textsuperscript{1}, Raffaele Marchesi\textsuperscript{2}, Alvaro Martinez-Perez\textsuperscript{3}, Maria-Cruz Villa-Uriol\textsuperscript{1} and Venet Osmani\textsuperscript{4}}

\date{}

\begin{document}
\onecolumn


    \noindent\small\textbf{ }\par
    \maketitle
    \vspace{-0.5em}
    {\noindent\fontsize{8.5}{11}\selectfont\sffamily
    $^{1}$Healthy Lifespan Institute, School of Computer Science, University of Sheffield, Sheffield, UK\\
    $^{2}$Data Science for Health, Fondazione Bruno Kessler, Trento, Italy\\
    $^{3}$School of Sociological Studies, Politics and International Relations, University of Sheffield, Sheffield, UK\\
    $^{4}$Digital Environment Research Institute, Queen Mary University of London, London, UK\par}
    \vspace{1em}
    \small

\abstractSection
{To develop and evaluate a generative model for multivariate clinical time series that reproduces mixed variable types and their temporal dynamics, generates targeted demographic subgroups, supports privacy-preserving data sharing, and mitigates representation bias.} 
{We introduce TACTdiff, a latent diffusion model that decodes each variable type through a dedicated output head, preserves temporal coherence, and uses group conditioning to generate either full synthetic populations or specific demographic groups. We benchmarked it against five baselines on three clinical cohorts (Sepsis, Hypotension, eICU) and two non-clinical datasets, evaluating fidelity, privacy, downstream utility, fairness and bias mitigation.} 
{TACTdiff achieved the lowest Wasserstein distance across all five datasets, with membership-inference attacks at chance. In the Sepsis cohort, a classifier trained solely on TACTdiff's synthetic data predicted mortality nearly as accurately as one trained on real data (AUROC 0.742 vs 0.748). In the Hypotension cohort, where the minority group was disadvantaged, augmenting real training data with TACTdiff's synthetic minority patients increased minority-group AUROC from 0.738 to 0.782 without degrading majority-group performance. In eICU, TACTdiff reproduced the rare mortality rate (1.9\% vs 1.8\% real), whereas three generative baselines produced less than half of it.} 
{Explicitly modelling mixed variable types alongside their temporal trajectories enhances the utility of synthetic clinical data for downstream predictive modelling. Furthermore, reliable conditional generation of targeted subgroups provides a practical foundation for bias mitigation.} 
{TACTdiff generates realistic, privacy-preserving synthetic clinical time series that preserve downstream predictive utility and improve performance for underrepresented minority groups without disadvantaging the majority group.} 
{electronic health records, synthetic data, deep learning, privacy, healthcare disparities} 

%

\section*{Introduction}

Access to high-quality clinical time series data is essential for predictive modelling, disease phenotyping and clinical decision support. However, regulatory requirements, governance policies and patient privacy concerns limit data sharing, hence slowing down research and clinical innovation. Synthetic data provides a scalable
mechanism to expand clinical data access
while safeguarding patient privacy \cite{van2024synthetic, ibrahim2025generative, loni2025review, hernandez2022synthetic}. Beyond privacy, targeted synthetic generation directly
remedies representation bias by rebalancing under-
represented demographic subgroups prior to downstream training.


Generative models such as variational autoencoders (VAEs) and generative adversarial networks (GANs) have demonstrated capability for high-dimensional data synthesis \cite{li2023generating, yoon2023ehr}. However, GANs frequently suffer from training instability and mode collapse, and VAEs can produce overly smoothed records that lack fine-grained detail. Diffusion presents another category of generative models which can learn complex joint distributions while training stably \cite{yang2026survey}.  Several studies have applied them to electronic health record (EHR) data. Tian et al.\cite{tian2024reliable} proposed a diffusion framework for privacy-preserving EHR time series data. Deng et al.\cite{10.1145/3711896.3737147} introduced target-guided diffusion to improve clinically relevant features for downstream prediction, and Naseer et al.\cite{inproceedings} used continuous-time diffusion to capture irregular sampling.

Clinical time series mix continuous measurements, ordinal severity scores and binary or categorical variables, with temporal dependencies, strong cross-feature correlations and skewed or heavy-tailed distributions. Most generative approaches model every variable with the same kind of distribution. Autoregressive (TimeGrad\cite{rasul2021autoregressive}) and observation-space (Diffusion-TS\cite{yuan2024diffusionts}) diffusion models generate values directly, and latent approaches first compress mixed-type data into a continuous space\cite{feng2024latent}. Both paradigms distort discrete and ordinal distributions, erode cross-feature dependencies, and generate temporally implausible trajectories. Moreover, existing EHR diffusion models lack conditional cohort generation, rendering them incapable of targeted demographic augmentation.

We developed TACTdiff to jointly preserve mixed
variable types and temporal trajectories
while enabling explicit demographic
conditioning. We benchmarked
TACTdiff across fidelity, privacy, utility,
fairness, and bias mitigation to establish
its capacity to elevate disadvantaged
subgroups without degrading majority-group accuracy. Our contributions are:

\begin{enumerate}
\item \textbf{Type-aware decoding of mixed variable types.} We propose TACTdiff, a latent diffusion model for clinical time series that decodes each variable type with its own output head. Continuous variables use a Gaussian mixture, severity scores an ordinal (cumulative-logit) model, and binary and nominal variables categorical probabilities.
\item \textbf{Temporal coherence.} TACTdiff standardises its latent sequences in the frequency domain and weights training towards the slow patterns that carry most of the real variance. This suppresses high-frequency jitter between timesteps. During sampling, TACTdiff also correlates its mixture-component choices and noise across consecutive timesteps.
\item \textbf{Group conditioning for bias mitigation.} A single trained TACTdiff model can generate either a full synthetic population or patients of chosen demographic groups only. These patients can be added to real training data to support underrepresented minority groups.
\item \textbf{Multi-axis evaluation against real-data references.} We compare TACTdiff with five baselines on three clinical and two non-clinical datasets over five runs, evaluating fidelity, privacy, utility, fairness and bias mitigation, each against a real-data reference. We also ablate each of its components.
\end{enumerate}

%


\section*{Materials and Methods}

\subsection*{TACTdiff Architecture}

\begin{figure*}
    \centering
    \includegraphics[width=1\textwidth]{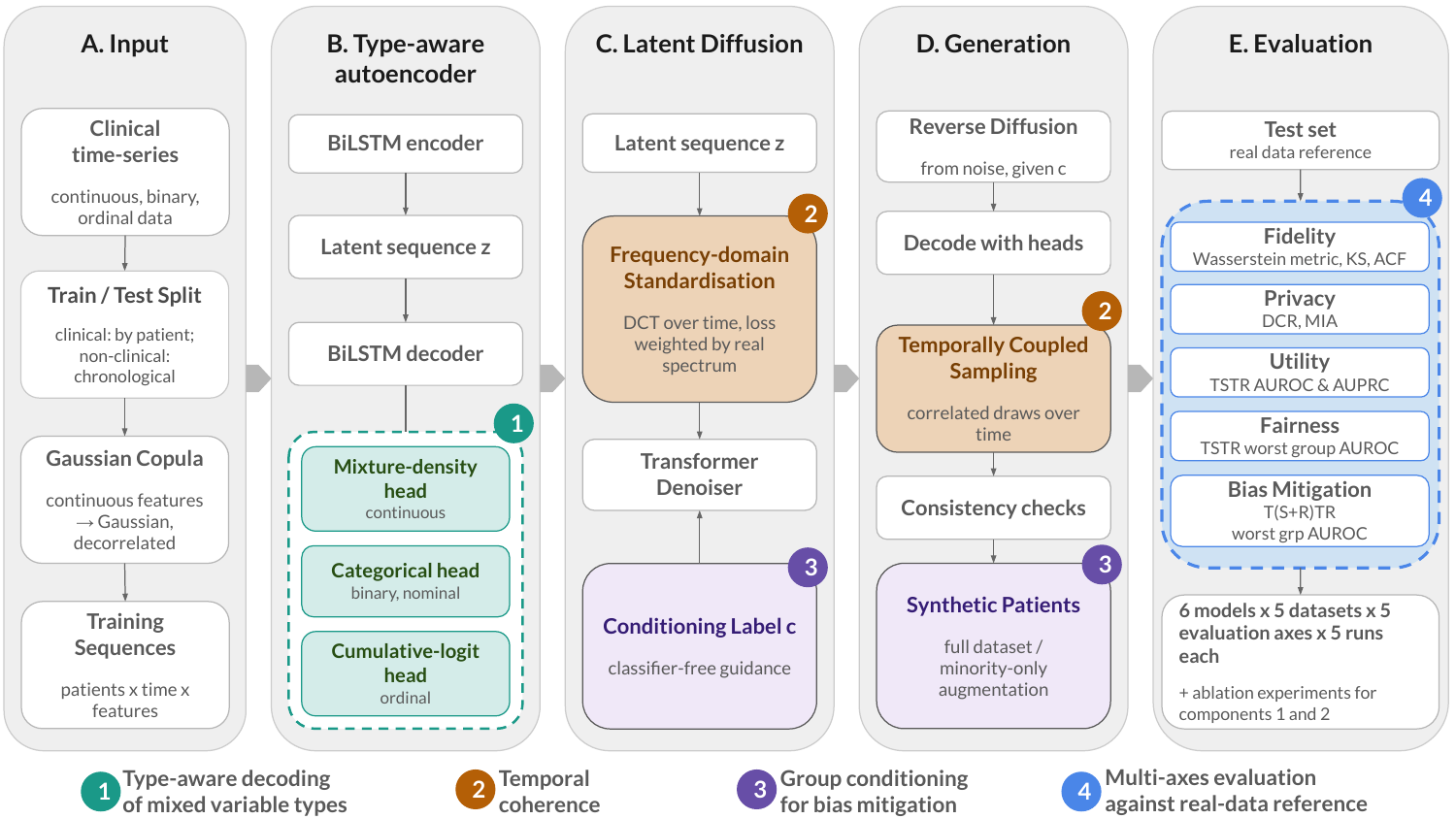}
    \caption{Overview of TACTdiff and its evaluation. \textbf{(A)} Input: each dataset is split into training and test sets (by patient for clinical data, chronologically for non-clinical data), and continuous features are mapped to Gaussian marginals and decorrelated with a Gaussian copula fitted on the training data, giving training sequences of patients by time by features. \textbf{(B)} A BiLSTM autoencoder maps each patient's sequence to a latent sequence $z$, and its decoder reconstructs each variable type with its own output head. \textbf{(C)} The latent sequences are standardised in the frequency domain and used to train a transformer denoiser, guided by a conditioning label $c$. \textbf{(D)} New patients are generated by reverse diffusion from noise given $c$, decoded with the type-specific heads using correlated draws over time, and checked for consistency, giving either a full synthetic dataset or minority-only patients for augmentation. \textbf{(E)} The synthetic data are evaluated against the real held-out test set on five axes, for six methods on five datasets over five runs, with an ablation of components 1 and 2. Numbered badges mark the four contributions of this paper.}
    \label{fig::main_fig}
\end{figure*}

TACTdiff (Figure~\ref{fig::main_fig}) generates synthetic patients in a learned latent space. Continuous features are first mapped to Gaussian marginals and decorrelated with a Gaussian copula\cite{li1999default} fitted on the training data. A type-aware autoencoder then learns to map each patient's mixed-type sequence to a latent sequence, and a conditional diffusion model is trained on these latents with the autoencoder frozen. New patients are generated by sampling latents with the diffusion model, decoding them and inverting the copula.

A bidirectional long short-term memory (BiLSTM) encoder\cite{schuster1997bidirectional} maps each sequence to a latent sequence. The decoder has a separate output head for each variable type (component \badge[mygreen]{1} in Figure~\ref{fig::main_fig}). Continuous variables use a Gaussian mixture\cite{karl1894contributions} with attention across features, ordinal scores a cumulative-logit model\cite{mccullagh1980regression}, and binary and nominal variables categorical probabilities. Optimising each output head under its native likelihood prevents majority-class smoothing and preserves rare binary clinical events.

Temporal structure is preserved at two points (component \badge[myorange]{2} in Figure~\ref{fig::main_fig}). Real clinical trajectories change slowly, so most of their variance lies in low temporal frequencies. Before diffusion, each latent sequence is transformed with the orthonormal discrete cosine transform $C$ over time and standardised per frequency. The diffusion loss is then weighted towards the frequencies that carry most of the real variance, so that generated sequences do not become noisy from one timestep to the next:
\begin{equation}
\tilde{c}_{k,d} = \frac{(C z_{\cdot,d})_k - \mu_{k,d}}{\sigma_{k,d}}, \qquad
\mathcal{L}_{\text{diff}} = \mathbb{E}\Big[\sum_{k,d} w_{k,d}\big(v_{k,d} - f_\theta(x_s, s, c)_{k,d}\big)^2\Big], \qquad
w_{k,d} \propto \sigma_{k,d}^{2\gamma},
\end{equation}
where $\mu_{k,d}$ and $\sigma_{k,d}$ are the mean and standard deviation of frequency $k$ of latent channel $d$ over the training latents, $f_\theta$ is the denoiser, $x_s$ the noised latent at diffusion step $s$, $c$ the conditioning label, $v$ the velocity target (a standard reparameterisation of the noise to be predicted) and $\gamma = 0.5$. During sampling, consecutive timesteps are kept consistent. The mixture component at timestep $t$ is chosen by inverse cumulative distribution over the mixture weights $\pi_t$, using a slowly varying random number from a first-order autoregressive (AR(1)) sequence with correlation $\rho = 0.9$,
\begin{equation}
u_t = \Phi(\eta_t), \qquad \eta_t = \rho\, \eta_{t-1} + \sqrt{1 - \rho^2}\, \epsilon_t, \qquad \epsilon_t \sim \mathcal{N}(0, 1),
\end{equation}
and the noise within the component follows the same process, so values evolve smoothly instead of switching at random.

The transformer denoiser is conditioned on a demographic label that modulates every layer and is randomly dropped during training, as in classifier-free guidance (component \badge[mypurple]{3} in Figure~\ref{fig::main_fig}). A single trained
model thus unifies full-population synthesis and targeted minority-cohort generation without retraining or wasteful post-hoc sample filtering.

Finally, structural rules of the real data are enforced on the decoded output, such as patient-level attributes held constant and treatment flags consistent with their doses. Implementation details and hyperparameters are given in Supplementary Appendix~E.

\subsection*{Datasets}

We evaluate TACTdiff on five datasets. The three clinical cohorts are Sepsis\cite{komorowski2018artificial} and Hypotension (Hypo in tables), both derived from the Medical Information Mart for Intensive Care (MIMIC-III) database\cite{johnson2016mimic}, and a cohort from the multi-centre eICU Collaborative Research Database\cite{pollard2019eicuphysionet}. The prediction outcome is 90-day mortality for Sepsis, vasopressor administration for Hypotension (vasopressor indicator and dose are therefore excluded from the classifier inputs), and ICU death for eICU. The two non-clinical datasets are the Appliances Energy Prediction dataset\cite{candanedo2017data} and Google's daily stock prices.

The clinical cohorts vary in time resolution (four-hourly, hourly and 15-minute), sequence length (15, 48, 16), outcome rate (about 28\%, 22\% and 2\%), mix of variable types, and minority-group size. Sepsis and Hypotension follow the extraction of Marchesi et al.\cite{marchesi2025generative}, which allows comparison with CA-GAN on the type of data it was designed for. Incorporating the multi-centre eICU
cohort provides external validation independent of single-centre MIMIC-III records. Stocks and Energy are standard benchmarks for time-series generation\cite{3454287.3454781}. Clinical cohorts are split by patient into training (80\%) and test (20\%) sets, and all generators are trained on the training set only. For fairness and bias mitigation, ethnicity is treated as two groups: a majority group (White patients in MIMIC-III, Caucasian patients in eICU) and a minority group (all other patients, including unknown ethnicity). The minority group makes up about 11\%, 12\% and 28\% of the three cohorts. MIMIC-III and eICU are de-identified and were accessed through PhysioNet under their data use agreements; as a secondary analysis of de-identified data, this study did not require separate ethics approval.

\subsection*{Baselines}

We compare TACTdiff with five baselines. TimeDiff\cite{tian2024reliable} is an unconditional diffusion model for EHR time series and our most closely related method. TimeGAN\cite{3454287.3454781} is an unconditional GAN-based generator for time series. DoppelGANger\cite{lin2020doppelganger} is a GAN for time series with static attributes that models continuous and categorical variables. CA-GAN\cite{marchesi2025generative} is a conditional augmentation GAN that generates conditioned synthetic patients. SMOTE-NC (Synthetic Minority Over-sampling Technique for Nominal and Continuous features)\cite{chawla2002smote} is a classical interpolation-based oversampling method for mixed-type data which generates minority-group data only. TimeDiff and DoppelGANger cannot be conditioned at generation time, so for bias mitigation their minority patients are obtained by filtering their samples by generated ethnicity (``filtered'' below). Each baseline uses the default settings of its public implementation, adapted only for sequence length, feature types and batch size, without hyperparameter search (TimeGAN: 5,000 iterations per training phase).

\subsection*{Evaluation}

We evaluate the synthetic data on five axes: fidelity, privacy, utility, fairness and bias mitigation (component \badge[myblue]{4} in Figure~\ref{fig::main_fig}). The design follows three principles, in line with recommendations by Nafis et al.\cite{nafis2025criticalarxiv} for standardised, multi-dimensional evaluation of synthetic data. First, every metric is compared with a real-data reference where one exists, so that the results can be judged against the real data and not in isolation. Second, the axes are read together: for example, a sample that is far from every real patient may look private at first but could instead be unrealistic. Third, every result is reported as the mean $\pm$ standard deviation over five independent runs.

\textbf{Fidelity} is measured by the Wasserstein distance\cite{vaserstein1969markov} and the Kolmogorov--Smirnov (KS) statistic\cite{kolmogorov1933sulla}, which are computed per feature and averaged over features and timesteps. It is also measured by the temporal autocorrelation error (TAE) which is the mean absolute difference between real and synthetic autocorrelations over lags 1 to 10. A lower score is better for all three.

\textbf{Privacy} is assessed by distance to closest record (DCR) and membership-inference attack (MIA)\cite{shokri2017membership}. DCR is the mean distance from each synthetic patient to its nearest real training patient. Because raw DCR also rewards unrealistic data, we divide it by the DCR of the real held-out test patients, the distance expected for genuinely new patients. A DCR ratio near 1 is ideal, below 1 suggests copying, and far above 1 suggests unrealistic samples. The MIA measures how well the training patients can be told apart from held-out patients by their distance to the nearest synthetic patient. This is summarised by the area under the receiver operating characteristic curve (AUROC; 0.5 = chance).

\textbf{Utility} follows the train-on-synthetic, test-on-real (TSTR) protocol. A classifier trained on each method's synthetic data is evaluated on the real test set by AUROC and the area under the precision--recall curve (AUPRC). The same classifier trained on the real training data is the reference. The classifier is a single-layer gated recurrent unit (GRU) network\cite{cho2014learning} that reads each patient's full multivariate sequence, with the same untuned settings for every method (Supplementary Appendix~E).

\textbf{Fairness} asks whether a classifier trained on synthetic data predicts the outcome equally well for the majority and minority groups. We evaluate fairness via subgroup predictive accuracy rather than demographic parity alone, as parity metrics can be trivially satisfied by uniformly degraded classifiers. We therefore report the worst-group AUROC of the TSTR classifier, the lower of the two group AUROCs, which is high only if the classifier serves both groups well. Demographic parity and calibration gaps are given in Supplementary Table~A1.

\textbf{Bias mitigation} follows the augmentation protocol of Marchesi et al.\cite{marchesi2025generative}, with our outcomes and the GRU classifier. The classifier is trained on the real training data alone, and on the real data plus minority-only synthetic patients sized to bring the minority group to parity with the majority. AUROC is computed per group on the real test set. The disadvantaged group is the one with the lower AUROC when training on real data alone. Because the gap between groups also narrows when one group's performance falls, we count augmentation as successfully mitigating bias only if it raises the disadvantaged group's AUROC without lowering that of the other group. Between-group gaps, per-group changes, and the outcome rate and temporal error of the added patients are given in Supplementary Table~A2.


\section*{Results}

\subsection*{Fidelity}

\begin{figure*}[!tbp]
    \centering
    \includegraphics[width=\textwidth]{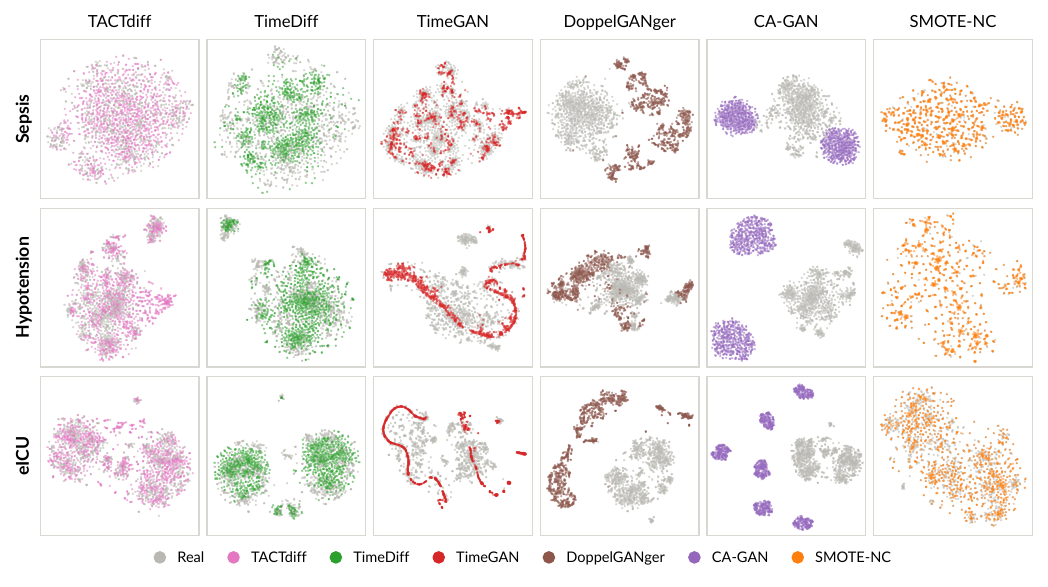}
    \caption{t-SNE projections of the real patients (grey) and each method's synthetic patients (coloured) on the three clinical datasets. Synthetic points interspersed with the real points indicate realistic samples, and separate clusters indicate synthetic patients unlike any real patient. SMOTE-NC's points overlap the real ones because it interpolates between real patients. Results show that TACTdiff's synthetic patients are interspersed with the real patients on all three datasets, including the smaller clusters on Sepsis and Hypotension, whereas the GAN baselines form clumps, thin filaments or separate clusters.}
    \label{fig::tsne_summary}
\end{figure*}

\begin{figure*}[!tbp]
    \centering
    \includegraphics[width=1\textwidth]{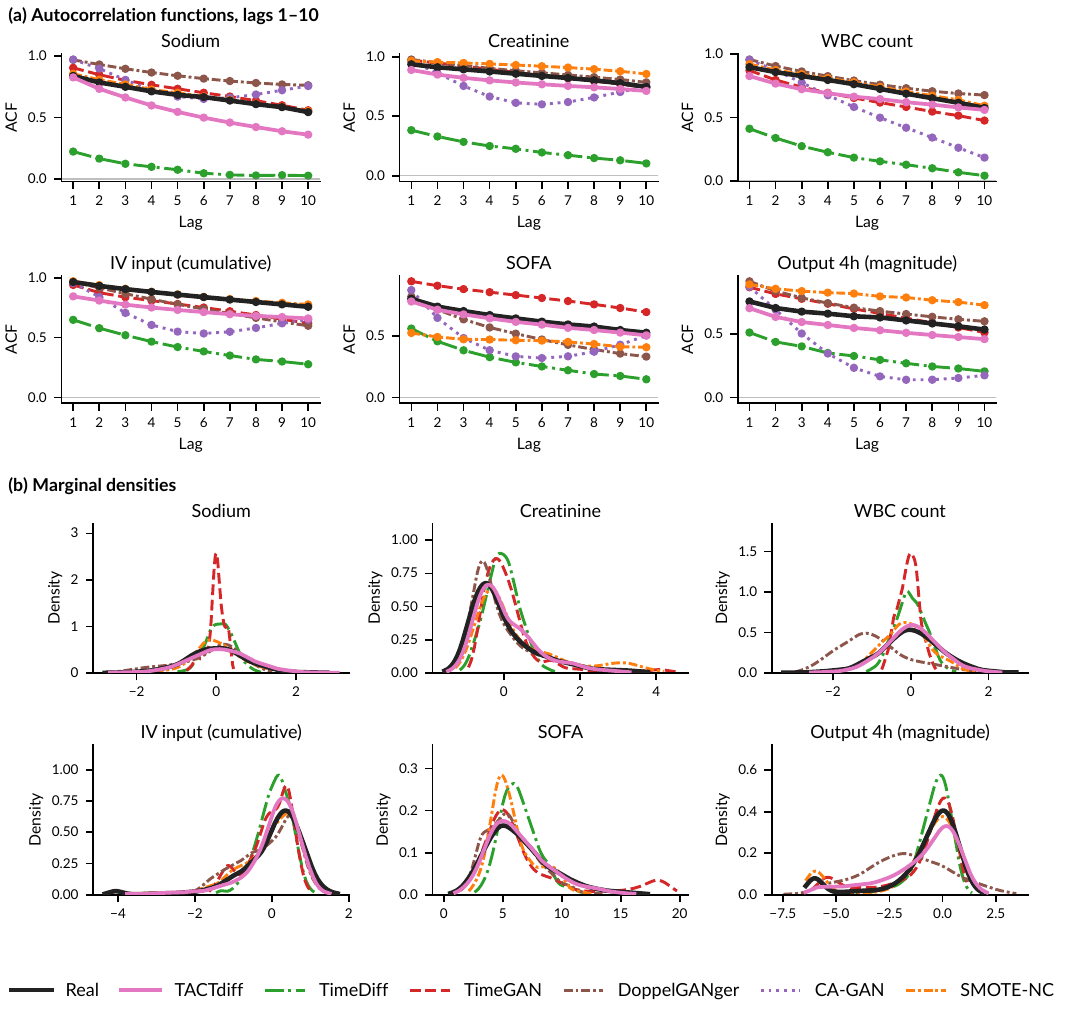}
    \caption{Temporal structure and marginal distributions of six Sepsis features, for the real data and each method's synthetic data. \textbf{(a)} Autocorrelation functions at lags 1--10; a lag is one timestep (4 hours). \textbf{(b)} Marginal densities (kernel density estimates). Results show that TACTdiff's autocorrelation follows the shape of the real decay and its densities are the closest to the real ones in most panels, whereas TimeDiff's autocorrelation decays too fast.}
    \label{fig::acf_kde}
\end{figure*}

TACTdiff outperformed all generative baselines on 10 of 15 dataset–metric combinations (Table~\ref{tab:fidelity}) and achieved the lowest Wasserstein distance on every dataset (on Hypotension within one standard deviation of TimeDiff). The exceptions are KS on Hypotension and eICU, where TimeDiff is better (0.251 vs 0.304 and 0.266 vs 0.335). On TAE, DoppelGANger, TimeDiff and TimeGAN are slightly better on Hypotension, Stocks and Energy, respectively (TimeGAN's lead on Energy is within its run-to-run spread). TACTdiff demonstrated consistent run-to-run stability (SD $\le$0.021 across all datasets and metrics), in sharp contrast to the severe training instability of DoppelGANger which varies widely on Sepsis and eICU (Wasserstein 0.836 $\pm$ 0.619 and 1.070 $\pm$ 0.393). SMOTE-NC, which interpolates between real records rather than generating new ones, is not ranked. In t-distributed stochastic neighbour embedding (t-SNE) projections (Figure~\ref{fig::tsne_summary}), TACTdiff's synthetic patients are interspersed with the real patients on all three clinical datasets, including the smaller, separate clusters on Sepsis and Hypotension. TACTdiff also reproduces the marginal densities and autocorrelation functions of the real data (Figure~\ref{fig::acf_kde}) and its rank-correlation structure (Figure~\ref{fig::kendall_mimic}; Hypotension and eICU in Supplementary Appendix~A). TimeGAN, by contrast, introduces strong spurious correlations.

\begin{figure*}[!tbp]
    \centering
    \includegraphics[width=0.7\textwidth]{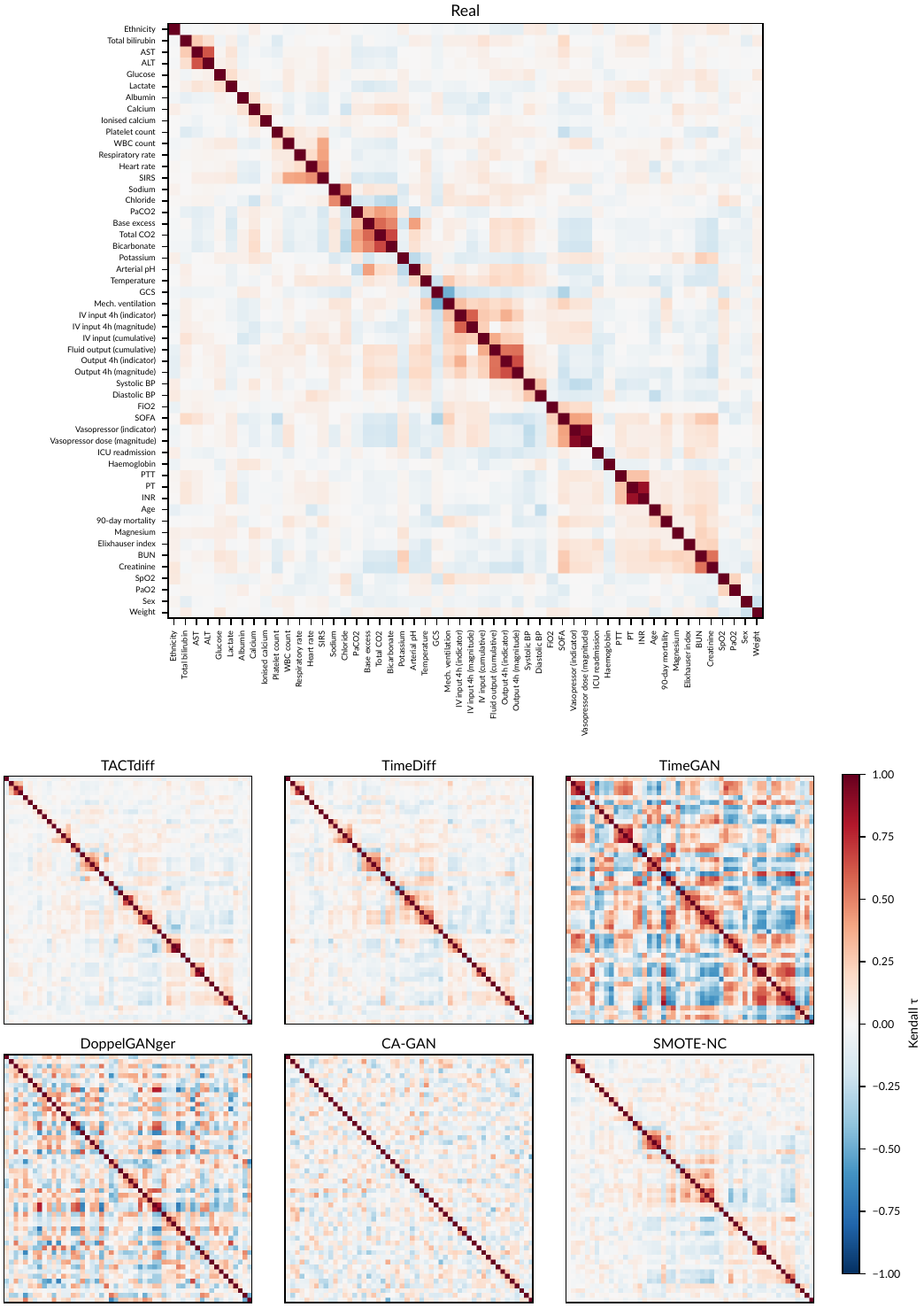}
    \caption{Kendall rank-correlation matrices of the real data and each method's synthetic data, Sepsis cohort (one run); Hypotension and eICU are shown in Supplementary Appendix~A. Results show that TACTdiff and TimeDiff reproduce the main correlation blocks of the real data, whereas TimeGAN introduces strong spurious correlations and CA-GAN's matrices show scattered correlations unrelated to the real structure.}
    \label{fig::kendall_mimic}
\end{figure*}

\begin{figure*}[!tbp]
    \centering
    \includegraphics[width=1\textwidth]{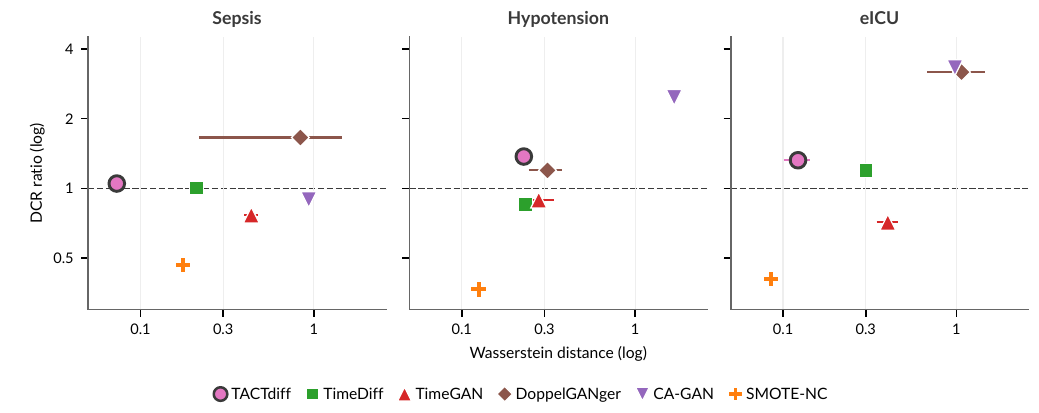}
    \caption{Fidelity and privacy on the clinical datasets (mean over 5 runs; bars, $\pm$1 standard deviation of the Wasserstein distance). Horizontal axis: Wasserstein distance (log scale; further left = more realistic). Vertical axis: DCR ratio (log scale); the dashed line (1) is the value for new real patients, values below it suggest copying, and values far above it suggest unrealistic data. Results show that TACTdiff is the most realistic generative model while its DCR ratio (1.05--1.37) stays close to 1. SMOTE-NC lies further left on Hypotension and eICU only because it interpolates training patients (ratio below 0.5).}
    \label{fig::fidelity_privacy}
\end{figure*}

\begin{table*}[]
\centering
\caption{Fidelity (mean $\pm$ std over 5 runs). Wass.\ = Wasserstein distance, KS = Kolmogorov--Smirnov statistic, TAE = temporal autocorrelation error; lower is better, and 0 is a perfect match for all three. Bold = best generative model; SMOTE-NC interpolates between real patients and is not ranked. Results show that TACTdiff has the lowest Wasserstein distance on all five datasets and is the best generative model on 10 of the 15 dataset--metric combinations.}
\label{tab:fidelity}
\footnotesize
\begin{tabular}{llccc}
\toprule
Dataset & Method & Wass. $\downarrow$ & KS $\downarrow$ & TAE $\downarrow$ \\
\midrule
\multirow{6}{*}{Sepsis} & TACTdiff & \textbf{0.073 $\pm$ 0.006} & \textbf{0.084 $\pm$ 0.002} & \textbf{0.089 $\pm$ 0.006} \\
 & TimeDiff & 0.210 $\pm$ 0.003 & 0.121 $\pm$ 0.001 & 0.360 $\pm$ 0.002 \\
 & TimeGAN & 0.436 $\pm$ 0.038 & 0.301 $\pm$ 0.027 & 0.224 $\pm$ 0.034 \\
 & DoppelGANger & 0.836 $\pm$ 0.619 & 0.295 $\pm$ 0.143 & 0.197 $\pm$ 0.028 \\
 & CA-GAN & 0.934 $\pm$ 0.002 & 0.634 $\pm$ 0.005 & 0.372 $\pm$ 0.074 \\
 & SMOTE-NC & 0.176 $\pm$ 0.003 & 0.113 $\pm$ 0.001 & 0.051 $\pm$ 0.001 \\
\midrule
\multirow{6}{*}{Hypo} & TACTdiff & \textbf{0.228 $\pm$ 0.019} & 0.304 $\pm$ 0.005 & 0.082 $\pm$ 0.003 \\
 & TimeDiff & 0.233 $\pm$ 0.002 & \textbf{0.251 $\pm$ 0.003} & 0.175 $\pm$ 0.003 \\
 & TimeGAN & 0.278 $\pm$ 0.061 & 0.323 $\pm$ 0.028 & 0.292 $\pm$ 0.117 \\
 & DoppelGANger & 0.312 $\pm$ 0.069 & 0.269 $\pm$ 0.025 & \textbf{0.073 $\pm$ 0.005} \\
 & CA-GAN & 1.680 $\pm$ 0.003 & 0.716 $\pm$ 0.003 & 0.361 $\pm$ 0.078 \\
 & SMOTE-NC & 0.125 $\pm$ 0.004 & 0.320 $\pm$ 0.002 & 0.031 $\pm$ 0.002 \\
\midrule
\multirow{6}{*}{eICU} & TACTdiff & \textbf{0.122 $\pm$ 0.021} & 0.335 $\pm$ 0.003 & \textbf{0.039 $\pm$ 0.006} \\
 & TimeDiff & 0.300 $\pm$ 0.004 & \textbf{0.266 $\pm$ 0.002} & 0.194 $\pm$ 0.004 \\
 & TimeGAN & 0.402 $\pm$ 0.056 & 0.454 $\pm$ 0.059 & 0.389 $\pm$ 0.149 \\
 & DoppelGANger & 1.070 $\pm$ 0.393 & 0.414 $\pm$ 0.069 & 0.310 $\pm$ 0.032 \\
 & CA-GAN & 0.980 $\pm$ 0.004 & 0.736 $\pm$ 0.014 & 0.368 $\pm$ 0.017 \\
 & SMOTE-NC & 0.085 $\pm$ 0.002 & 0.385 $\pm$ 0.001 & 0.105 $\pm$ 0.004 \\
\midrule
\multirow{4}{*}{Stocks} & TACTdiff & \textbf{0.009 $\pm$ 0.001} & \textbf{0.028 $\pm$ 0.005} & 0.021 $\pm$ 0.002 \\
 & TimeDiff & 0.039 $\pm$ 0.009 & 0.204 $\pm$ 0.016 & \textbf{0.018 $\pm$ 0.005} \\
 & TimeGAN & 0.043 $\pm$ 0.006 & 0.186 $\pm$ 0.008 & 0.042 $\pm$ 0.014 \\
 & DoppelGANger & 0.059 $\pm$ 0.020 & 0.275 $\pm$ 0.090 & 0.055 $\pm$ 0.045 \\
\midrule
\multirow{4}{*}{Energy} & TACTdiff & \textbf{0.024 $\pm$ 0.003} & \textbf{0.104 $\pm$ 0.009} & 0.067 $\pm$ 0.004 \\
 & TimeDiff & 0.039 $\pm$ 0.001 & 0.136 $\pm$ 0.002 & 0.094 $\pm$ 0.001 \\
 & TimeGAN & 0.028 $\pm$ 0.002 & 0.127 $\pm$ 0.009 & \textbf{0.060 $\pm$ 0.026} \\
 & DoppelGANger & 0.052 $\pm$ 0.013 & 0.169 $\pm$ 0.033 & 0.070 $\pm$ 0.023 \\
\bottomrule
\end{tabular}
\end{table*}

\subsection*{Privacy}

Across all clinical cohorts, TACTdiff exhibited zero evidence of patient memorisation, maintaining chance-level membership-inference AUROC (0.502–0.514) and near-ideal DCR ratios
(1.05–1.37) closely matching held-out real patients (Table \ref{tab:privacy}). TimeGAN's ratios are below 1 on every clinical dataset (0.71--0.89), so its samples sit closer to the training data than new patients do. A ratio far above 1 is not a privacy advantage. CA-GAN on Hypotension and eICU (2.47, 3.32) and DoppelGANger on eICU (3.18) produce samples far from any real patient, consistent with their poorer fidelity and separate t-SNE clusters (Figure~\ref{fig::tsne_summary}).  

The fidelity-privacy tradeoff\cite{yale2020generation,adams2025fidelity} is well documented. Figure~\ref{fig::fidelity_privacy} plots fidelity (Wasserstein distance) against privacy (DCR ratio) for each generation model. TACTdiff scores the lowest Wasserstein distance of the generative models while its DCR ratio is near 1, which signifies a good balance between fidelity and privacy.

\begin{table*}[]
\centering
\caption{Privacy (mean $\pm$ std over 5 runs). DCR = mean distance from each synthetic record to its closest real training record. DCR ratio = DCR divided by the Real (baseline) DCR; $\approx$1 is ideal, $<$1 suggests copying and $>$1 suggests unrealistic data. MIA = membership-inference attack AUROC; 0.5 = chance. Bold = MIA closest to 0.5. The Real (baseline) DCR is that of the real held-out test patients. For SMOTE-NC, which generates only minority patients, it is that of the held-out minority patients (Sepsis 29.617, Hypotension 21.271, eICU 12.173). On Stocks and Energy, the chronological split shifts the test windows away from the training windows, so the baseline is the leave-one-out distance between training windows, and every method has a high MIA. Results show that TACTdiff's MIA is at chance and its DCR ratio close to 1 on the clinical datasets, so it shows no sign of memorising training patients.}
\label{tab:privacy}
\footnotesize
\begin{tabular}{llccc}
\toprule
Dataset & Method & DCR & DCR ratio & MIA $\downarrow$ \\
\midrule
\multirow{7}{*}{Sepsis} & \textit{Real (baseline)} & \textit{27.598} & \textit{1.00} & --- \\
 & TACTdiff & 28.949 $\pm$ 0.138 & 1.05 & 0.502 $\pm$ 0.003 \\
 & TimeDiff & 27.713 $\pm$ 0.156 & 1.00 & 0.502 $\pm$ 0.002 \\
 & TimeGAN & 21.176 $\pm$ 0.844 & 0.77 & \textbf{0.501 $\pm$ 0.002} \\
 & DoppelGANger & 45.769 $\pm$ 19.777 & 1.66 & 0.498 $\pm$ 0.005 \\
 & CA-GAN & 24.667 $\pm$ 0.269 & 0.89 & 0.502 $\pm$ 0.000 \\
 & SMOTE-NC & 13.832 $\pm$ 0.039 & 0.47 & 0.996 $\pm$ 0.001 \\
\midrule
\multirow{7}{*}{Hypo} & \textit{Real (baseline)} & \textit{20.471} & \textit{1.00} & --- \\
 & TACTdiff & 28.089 $\pm$ 0.849 & 1.37 & \textbf{0.514 $\pm$ 0.002} \\
 & TimeDiff & 17.471 $\pm$ 0.110 & 0.85 & 0.515 $\pm$ 0.002 \\
 & TimeGAN & 18.226 $\pm$ 2.624 & 0.89 & 0.515 $\pm$ 0.003 \\
 & DoppelGANger & 24.478 $\pm$ 2.913 & 1.20 & 0.516 $\pm$ 0.001 \\
 & CA-GAN & 50.550 $\pm$ 0.042 & 2.47 & \textbf{0.514 $\pm$ 0.001} \\
 & SMOTE-NC & 7.786 $\pm$ 0.109 & 0.37 & 0.910 $\pm$ 0.007 \\
\midrule
\multirow{7}{*}{eICU} & \textit{Real (baseline)} & \textit{10.745} & \textit{1.00} & --- \\
 & TACTdiff & 14.207 $\pm$ 1.751 & 1.32 & \textbf{0.508 $\pm$ 0.001} \\
 & TimeDiff & 12.809 $\pm$ 0.070 & 1.19 & 0.510 $\pm$ 0.001 \\
 & TimeGAN & 7.671 $\pm$ 2.570 & 0.71 & \textbf{0.508 $\pm$ 0.002} \\
 & DoppelGANger & 34.141 $\pm$ 12.532 & 3.18 & 0.510 $\pm$ 0.005 \\
 & CA-GAN & 35.657 $\pm$ 0.120 & 3.32 & 0.513 $\pm$ 0.000 \\
 & SMOTE-NC & 4.936 $\pm$ 0.112 & 0.41 & 0.761 $\pm$ 0.004 \\
\midrule
\multirow{5}{*}{Stocks} & \textit{Real (baseline)} & \textit{1.407} & \textit{1.00} & --- \\
 & TACTdiff & 1.621 $\pm$ 0.029 & 1.15 & 0.839 $\pm$ 0.005 \\
 & TimeDiff & 2.024 $\pm$ 0.039 & 1.44 & 0.856 $\pm$ 0.023 \\
 & TimeGAN & 1.421 $\pm$ 0.199 & 1.01 & 0.969 $\pm$ 0.010 \\
 & DoppelGANger & 2.670 $\pm$ 0.997 & 1.90 & \textbf{0.671 $\pm$ 0.164} \\
\midrule
\multirow{5}{*}{Energy} & \textit{Real (baseline)} & \textit{10.238} & \textit{1.00} & --- \\
 & TACTdiff & 16.861 $\pm$ 0.273 & 1.65 & 0.873 $\pm$ 0.007 \\
 & TimeDiff & 15.555 $\pm$ 0.037 & 1.52 & 0.859 $\pm$ 0.012 \\
 & TimeGAN & 15.835 $\pm$ 0.496 & 1.55 & 0.842 $\pm$ 0.012 \\
 & DoppelGANger & 19.767 $\pm$ 1.105 & 1.93 & \textbf{0.822 $\pm$ 0.058} \\
\bottomrule
\end{tabular}
\end{table*}

\subsection*{Utility}

TACTdiff achieved the highest downstream
AUROC and AUPRC among all generative baselines across every clinical cohort (Table~\ref{tab:utility}). On Sepsis, TACTdiff matched real-data predictive performance (AUROC
0.742 ± 0.012 vs. 0.748 ± 0.006) while outperforming the next-best generative model,
TimeDiff, by +0.109 AUROC (0.633 ± 0.009). On Hypotension (0.798 $\pm$ 0.020 vs TimeDiff 0.778 $\pm$ 0.019; real data 0.835) and eICU (0.725 $\pm$ 0.040 vs 0.706 $\pm$ 0.043; real data 0.872), the difference from TimeDiff is within about one standard deviation. On eICU, TACTdiff matches the real mortality rate on average (1.9\% vs 1.8\%; $\pm$1.1 percentage points between runs). SMOTE-NC, whose interpolated minority patients are added to the real training data, scores close to the real data (0.742, 0.820 and 0.846). CA-GAN's synthetic labels are single-class on all three datasets. On eICU, TimeGAN and DoppelGANger generate less than half the real mortality rate (0.4\% and below 0.1\%), so their scores there are not meaningful.

\begin{table*}[]
\centering
\caption{Utility (TSTR; mean $\pm$ std over 5 runs). AUROC and AUPRC on the real test set of a GRU classifier trained on each method's synthetic data; higher is better. Real (baseline) = the same classifier trained on the real training data. $\Delta$AUROC = Real (baseline) AUROC $-$ method's AUROC; 0 is ideal. Bold = best generative model. SMOTE-NC's minority patients are added to the real training data, so it is not ranked. CA-GAN's synthetic labels are single-class on all three datasets, and TimeGAN and DoppelGANger generate less than half the real outcome rate on eICU, so these scores are not meaningful. Results show that TACTdiff has the highest AUROC and AUPRC of the generative models on every dataset.}
\label{tab:utility}
\footnotesize
\begin{tabular}{llccc}
\toprule
Dataset & Method & AUROC $\uparrow$ & $\Delta$AUROC & AUPRC $\uparrow$ \\
\midrule
\multirow{7}{*}{Sepsis} & \textit{Real (baseline)} & \textit{0.748 $\pm$ 0.006} & --- & \textit{0.574 $\pm$ 0.004} \\
 & TACTdiff & \textbf{0.742 $\pm$ 0.012} & \textbf{0.006} & \textbf{0.540 $\pm$ 0.020} \\
 & TimeDiff & 0.633 $\pm$ 0.009 & 0.115 & 0.432 $\pm$ 0.015 \\
 & TimeGAN & 0.631 $\pm$ 0.038 & 0.117 & 0.410 $\pm$ 0.053 \\
 & DoppelGANger & 0.600 $\pm$ 0.071 & 0.148 & 0.406 $\pm$ 0.062 \\
 & CA-GAN & 0.470 $\pm$ 0.033 & 0.278 & 0.299 $\pm$ 0.022 \\
 & SMOTE-NC & 0.742 $\pm$ 0.005 & 0.006 & 0.588 $\pm$ 0.010 \\
\midrule
\multirow{7}{*}{Hypo} & \textit{Real (baseline)} & \textit{0.835 $\pm$ 0.006} & --- & \textit{0.661 $\pm$ 0.007} \\
 & TACTdiff & \textbf{0.798 $\pm$ 0.020} & \textbf{0.037} & \textbf{0.601 $\pm$ 0.029} \\
 & TimeDiff & 0.778 $\pm$ 0.019 & 0.057 & 0.524 $\pm$ 0.018 \\
 & TimeGAN & 0.550 $\pm$ 0.071 & 0.285 & 0.294 $\pm$ 0.057 \\
 & DoppelGANger & 0.700 $\pm$ 0.023 & 0.135 & 0.445 $\pm$ 0.039 \\
 & CA-GAN & 0.554 $\pm$ 0.078 & 0.281 & 0.270 $\pm$ 0.053 \\
 & SMOTE-NC & 0.820 $\pm$ 0.011 & 0.015 & 0.641 $\pm$ 0.013 \\
\midrule
\multirow{7}{*}{eICU} & \textit{Real (baseline)} & \textit{0.872 $\pm$ 0.020} & --- & \textit{0.275 $\pm$ 0.046} \\
 & TACTdiff & \textbf{0.725 $\pm$ 0.040} & \textbf{0.147} & \textbf{0.137 $\pm$ 0.032} \\
 & TimeDiff & 0.706 $\pm$ 0.043 & 0.166 & 0.102 $\pm$ 0.027 \\
 & TimeGAN & 0.598 $\pm$ 0.043 & 0.274 & 0.039 $\pm$ 0.008 \\
 & DoppelGANger & 0.506 $\pm$ 0.073 & 0.366 & 0.044 $\pm$ 0.021 \\
 & CA-GAN & 0.493 $\pm$ 0.075 & 0.379 & 0.068 $\pm$ 0.044 \\
 & SMOTE-NC & 0.846 $\pm$ 0.024 & 0.026 & 0.272 $\pm$ 0.060 \\
\bottomrule
\end{tabular}
\end{table*}

eICU has few outcome events: 110 deaths among 5,772 patients, 26 of them in the test set and only 10 among its 333 minority-group patients. Its outcome-based results are therefore noisier than those on Sepsis and Hypotension, as the larger standard deviations show, and 10 minority-group deaths are too few for reliable group-level estimates.

\subsection*{Fairness}

Under TSTR, TACTdiff has the highest worst-group AUROC of the generative models on all three cohorts (0.730, 0.785 and 0.684 on Sepsis, Hypotension and eICU, against 0.624, 0.751 and 0.678 for TimeDiff; Table~\ref{tab:fairness_bias}). On Hypotension, its worst-group AUROC is even higher than with the real data (0.738). Compared with the classifier trained on real data, the minority group is predicted better (0.790 vs 0.738) and the majority group worse (0.802 vs 0.846). Its demographic parity difference is the lowest of the generative models on Sepsis and Hypotension, whereas its calibration gap is larger than the real data's on all three cohorts (Supplementary Table~A1).

\subsection*{Bias Mitigation}

With the classifier trained on the real data alone, the disadvantaged group differs between cohorts (Table~\ref{tab:fairness_bias}, right). It is the majority group on Sepsis (AUROC 0.746 vs 0.770) and eICU (0.859 vs 0.896), and the minority group on Hypotension (0.738 vs 0.846; gap 0.108). Augmentation is therefore most needed on Hypotension. Augmenting real training data with TACTdiff's synthetic minority patients delivered the largest minority-group AUROC gain of any method (+0.044 ± 0.018, reaching 0.782) while preserving majority-group AUROC (0.850 vs. 0.846) and reducing the inter-group disparity gap from 0.108 to 0.067 ± 0.029 (Supplementary Table~A2). Filtered TimeDiff (+0.032) and CA-GAN (+0.031) follow, filtered DoppelGANger gains less (+0.016), and SMOTE-NC lowers minority-group AUROC ($-$0.035). TimeGAN is not included, because it generates too few minority patients (Supplementary Appendix~B).

On Sepsis, where the baseline gap is small (0.024), TACTdiff raises both groups' AUROC slightly (+0.010 and +0.005) and has the highest worst-group AUROC, together with CA-GAN (0.754, against 0.746 for real data alone). Filtered TimeDiff and CA-GAN give smaller gaps (0.013 and 0.007, averaged per run; Supplementary Table~A2), but they do so by lowering both groups' AUROC and the minority group's, respectively. A narrower gap is therefore not by itself evidence of mitigation. On eICU, every augmentation lowers both groups' AUROC slightly on average; with only 10 deaths among the minority test patients, these estimates are imprecise.

TACTdiff's added patients have outcome rates close to the real minority group's and the lowest temporal autocorrelation error of the generative methods. Filtered TimeDiff's have realistic outcome rates but 2.8 to 5 times higher autocorrelation error (Supplementary Table~A2). TACTdiff also generates its minority patients directly, whereas filtering TimeDiff required drawing 8 to 10 times more patients than were kept.

\begin{table*}[!tbp]
\centering
\caption{Fairness and bias mitigation (mean $\pm$ std over 5 runs; AUROC on the real test set; same GRU classifier as Table~\ref{tab:utility}). \textbf{Fairness (TSTR)}: worst-group AUROC of the classifier trained on each method's synthetic data only. \textbf{Bias mitigation (T(S+R)TR)}: per-group AUROC of the classifier trained on the real training data plus each method's minority-only synthetic patients, which bring the minority group to parity. Worst-Grp.\ = the lower of the two group AUROCs in each run, averaged over runs, so it can be below both group means. Real (baseline) = the classifier trained on the real training data alone, the reference for both blocks. Bold = best generative model. ---: TimeGAN generates too few minority patients for augmentation. Results show that TACTdiff gives the highest worst-group AUROC of the generative models under TSTR, and that on Hypotension, where the minority group is disadvantaged, its synthetic minority patients raise minority-group AUROC the most (from 0.738 to 0.782) without lowering the majority group.}
\label{tab:fairness_bias}
\footnotesize
\begin{adjustbox}{max width=\textwidth}
\begin{tabular}{llc@{\hspace{14pt}}ccc}
\toprule
 & & Fairness (TSTR) & \multicolumn{3}{c}{Bias mitigation (T(S+R)TR)} \\
\cmidrule(lr){3-3}\cmidrule(lr){4-6}
Dataset & Method & Worst-Grp.\ $\uparrow$ & AUROC (Maj.) $\uparrow$ & AUROC (Min.) $\uparrow$ & Worst-Grp.\ $\uparrow$ \\
\midrule
\multirow{7}{*}{Sepsis} & \textit{Real (baseline)} & \textit{0.746 $\pm$ 0.006} & \textit{0.746 $\pm$ 0.006} & \textit{0.770 $\pm$ 0.011} & \textit{0.746 $\pm$ 0.006} \\
 & TACTdiff & \textbf{0.730 $\pm$ 0.026} & 0.756 $\pm$ 0.005 & 0.775 $\pm$ 0.018 & \textbf{0.754 $\pm$ 0.005} \\
 & TimeDiff & 0.624 $\pm$ 0.020 & 0.736 $\pm$ 0.007 & 0.743 $\pm$ 0.012 & 0.733 $\pm$ 0.005 \\
 & TimeGAN & 0.629 $\pm$ 0.036 & --- & --- & --- \\
 & DoppelGANger & 0.576 $\pm$ 0.071 & 0.750 $\pm$ 0.009 & 0.771 $\pm$ 0.007 & 0.750 $\pm$ 0.009 \\
 & CA-GAN & 0.451 $\pm$ 0.047 & 0.757 $\pm$ 0.005 & 0.758 $\pm$ 0.012 & \textbf{0.754 $\pm$ 0.006} \\
 & SMOTE-NC & 0.730 $\pm$ 0.013 & 0.746 $\pm$ 0.007 & 0.745 $\pm$ 0.035 & 0.730 $\pm$ 0.013 \\
\midrule
\multirow{7}{*}{Hypo} & \textit{Real (baseline)} & \textit{0.738 $\pm$ 0.015} & \textit{0.846 $\pm$ 0.007} & \textit{0.738 $\pm$ 0.015} & \textit{0.738 $\pm$ 0.015} \\
 & TACTdiff & \textbf{0.785 $\pm$ 0.022} & 0.850 $\pm$ 0.010 & 0.782 $\pm$ 0.024 & \textbf{0.782 $\pm$ 0.024} \\
 & TimeDiff & 0.751 $\pm$ 0.023 & 0.844 $\pm$ 0.006 & 0.770 $\pm$ 0.019 & 0.770 $\pm$ 0.019 \\
 & TimeGAN & 0.534 $\pm$ 0.073 & --- & --- & --- \\
 & DoppelGANger & 0.683 $\pm$ 0.034 & 0.835 $\pm$ 0.018 & 0.754 $\pm$ 0.019 & 0.754 $\pm$ 0.019 \\
 & CA-GAN & 0.520 $\pm$ 0.108 & 0.851 $\pm$ 0.006 & 0.769 $\pm$ 0.013 & 0.769 $\pm$ 0.013 \\
 & SMOTE-NC & 0.703 $\pm$ 0.048 & 0.843 $\pm$ 0.014 & 0.703 $\pm$ 0.048 & 0.703 $\pm$ 0.048 \\
\midrule
\multirow{7}{*}{eICU} & \textit{Real (baseline)} & \textit{0.859 $\pm$ 0.019} & \textit{0.859 $\pm$ 0.019} & \textit{0.896 $\pm$ 0.028} & \textit{0.859 $\pm$ 0.019} \\
 & TACTdiff & \textbf{0.684 $\pm$ 0.063} & 0.854 $\pm$ 0.019 & 0.884 $\pm$ 0.031 & 0.845 $\pm$ 0.014 \\
 & TimeDiff & 0.678 $\pm$ 0.059 & 0.838 $\pm$ 0.010 & 0.882 $\pm$ 0.010 & 0.838 $\pm$ 0.010 \\
 & TimeGAN & 0.568 $\pm$ 0.050 & --- & --- & --- \\
 & DoppelGANger & 0.464 $\pm$ 0.085 & 0.810 $\pm$ 0.038 & 0.862 $\pm$ 0.048 & 0.810 $\pm$ 0.038 \\
 & CA-GAN & 0.436 $\pm$ 0.057 & 0.846 $\pm$ 0.018 & 0.881 $\pm$ 0.019 & \textbf{0.846 $\pm$ 0.018} \\
 & SMOTE-NC & 0.838 $\pm$ 0.017 & 0.843 $\pm$ 0.013 & 0.860 $\pm$ 0.033 & 0.838 $\pm$ 0.017 \\
\bottomrule
\end{tabular}
\end{adjustbox}
\end{table*}

\subsection*{Ablation}

Ablating each architectural component substantially impaired its targeted capability,
confirming that every module is essential (Figure~\ref{fig::ablation}; all variants and datasets in Supplementary Appendix~C). Without type-aware decoding, outcomes are under-generated (0.46 and 0.15 of the real rate on Hypotension and eICU), and although overall AUROC is little affected, worst-group AUROC on Hypotension falls from 0.785 to 0.737. Without temporally coupled sampling, which reuses the trained networks and changes only the sampling, the lag-1 autocorrelation error roughly triples on Sepsis and eICU. On Sepsis, TSTR AUROC also falls from 0.742 to 0.675 in all five runs, which accounts for most of TACTdiff's advantage over TimeDiff (0.633). On Hypotension and eICU, utility is unchanged within the run-to-run variation. Removing frequency-domain standardisation as well further raises the lag-1 error on all five datasets, although the variant without it has a slightly lower Wasserstein distance on four of five datasets.

\begin{figure*}[!tbp]
    \centering
    \includegraphics[width=1\textwidth]{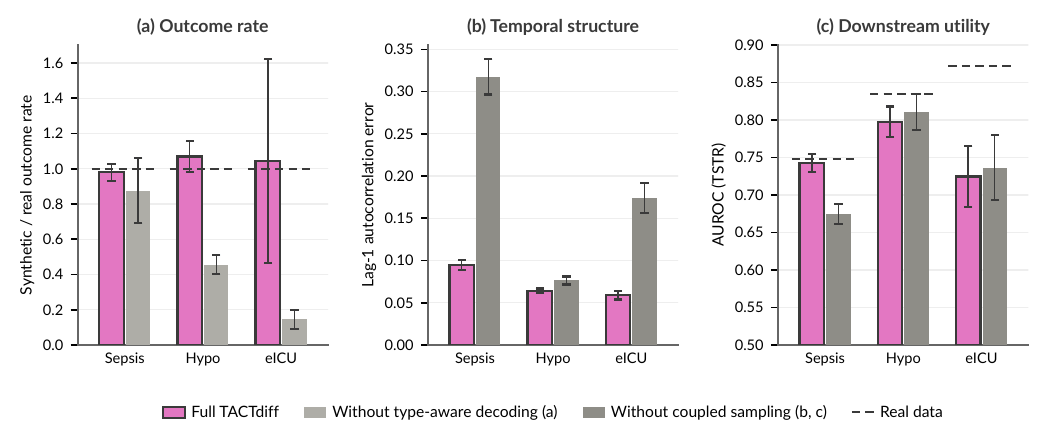}
    \caption{Ablation of TACTdiff on the clinical datasets (mean $\pm$ std over 5 runs). \textbf{(a)} Synthetic outcome rate relative to the real rate, with and without type-aware decoding; the dashed line (1) is the real rate. \textbf{(b)} Lag-1 autocorrelation error, with and without temporally coupled sampling; lower is better. \textbf{(c)} TSTR AUROC of the GRU classifier, with and without temporally coupled sampling; the dashed line is the classifier trained on real data. Results show that each component improves the property it targets: without type-aware decoding, outcomes are under-generated on Hypotension and eICU, and without coupled sampling, the lag-1 error roughly triples on Sepsis and eICU and Sepsis AUROC falls from 0.742 to 0.675.}
    \label{fig::ablation}
\end{figure*}


\section*{Discussion}

TACTdiff has the lowest Wasserstein distance of the methods compared on every dataset, is best on 10 of the 15 fidelity comparisons, and shows no sign of memorisation. Ablation experiments show that each component is needed for the property it targets, with frequency-domain standardisation trading a small cost in marginal fidelity for temporal structure.

As a source of training data for a sequence classifier, TACTdiff gives the highest utility and worst-group AUROC of the generative models on all three clinical datasets. Marginal distribution
fidelity alone fails to predict downstream clinical utility. Although TimeDiff achieved lower KS statistics on Hypotension and eICU, its temporal autocorrelation error was two- to five-fold higher than TACTdiff's. Relying solely on marginal metrics mischaracterises sequence quality; benchmarks for longitudinal EHR synthesis must mandate temporal correlation metrics alongside marginal fidelity. The advantage over TimeDiff is clear on Sepsis but within about one standard deviation on Hypotension and eICU, where all generators remain well below the real-data reference.

For bias mitigation, which group is disadvantaged differs between cohorts, so the group to augment should be chosen from per-group performance on real data rather than assumed to be the minority group. On Hypotension, TACTdiff's synthetic minority patients give the largest gain for that group without lowering the majority group's performance. TACTdiff also generates them directly, whereas filtering an unconditional model's output required drawing 8 to 10 times more patients than were kept. CA-GAN, designed for this augmentation protocol\cite{marchesi2025generative}, also raises minority-group AUROC on Hypotension, although its added patients have no positive outcomes. This suggests that part of the benefit comes from adding the group's feature patterns rather than outcome-specific signal. SMOTE-NC lowers minority-group AUROC on Hypotension; its interpolated patients lie close to the few real minority patients (DCR ratio 0.37), which may lead the classifier to overfit them. The benefit of any augmentation is likely bounded by the few real minority patients from which every generator learns. With small minority test groups (95, 80 and 333 patients, of whom 30, 17 and 10 have the outcome), the between-group gap alone cannot separate the stronger methods, but the per-group changes can. Narrowing disparity gaps by degrading
majority-group accuracy constitutes `levelling down' rather than genuine bias mitigation; fairness evaluations must therefore report per-group performance alongside aggregate disparity metrics.

Our findings establish two actionable deployment
pathways: data custodians can release privacy-vetted synthetic cohorts for external  benchmarking and training, while model developers can directly augment under-represented cohorts using a single trained generator—provided per-group gains are verified.

\textbf{Limitations.} Five methodological limitations bound the interpretation of our
results and define priorities for future
validation. First, low mortality counts in
eICU (110 deaths overall; 10 among
minority test patients) limit the
statistical precision of subgroup
outcome estimates. Second, the baseline models were run with the default settings of their public implementations and without additional hyperparameter search, so their results may be conservative. Third, ethnicity was collapsed into two groups, which may hide the differences within smaller minority ethnicity groups. Fourth, privacy was assessed with distance-based measures, which may not cover all attacks. TACTdiff offers no formal guarantee such as differential privacy. Finally, the synthetic trajectories have not been reviewed by clinicians for plausibility.


\section*{Conclusion}

TACTdiff establishes a unified, type-aware latent diffusion framework for multivariate clinical time series that seamlessly supports both full
population synthesis and targeted minority augmentation within a single trained model.
Across five datasets and multiple evaluation axes, TACTdiff achieved superior distributional fidelity and the highest downstream predictive utility among all generative baselines with zero evidence of patient memorisation. Crucially, targeted augmentation with TACTdiff remediated subgroup performance disparities without compromising majority-group accuracy, offering a practical, privacy-conscious foundation for equitable clinical machine learning. Future work will extend validation across diverse downstream architectures, larger multi-ethnic cohorts with higher event counts, and formal clinician
plausibility reviews.


\section*{Acknowledgments}

This work used the Stanage high-performance computing cluster at the University of Sheffield.

\section*{Author Contributions}

Nazia Nafis: Conceptualization, Data curation, Investigation, Methodology, Writing – original draft. Raffaele Marchesi: Data curation, Methodology. Alvaro Martinez-Perez: Supervision, Writing – review and editing. Maria-Cruz Villa-Uriol: Supervision, Writing – review and editing. Venet Osmani: Conceptualization, Methodology, Supervision, Writing – review and editing.

\section*{Funding}

This research was supported by funding from the
Engineering and Physical Sciences Research Council (EPSRC), through a studentship via the Healthy Lifespan Institute at the University of Sheffield.

\section*{Competing Interests}

The authors declare no competing interests.

\section*{Data Availability}

The clinical datasets are derived from MIMIC-III\cite{johnson2016mimic,johnson2016mimicphysionet} and the eICU Collaborative Research Database (version 2.0)\cite{pollard2018eicu,pollard2019eicuphysionet}, which are available through PhysioNet\cite{goldberger2000physionet} to credentialed users who complete the required training and sign the data use agreement. The Sepsis cohort was extracted with the code of Komorowski et al.\cite{komorowski2018artificial} and the Hypotension cohort following Marchesi et al.\cite{marchesi2025generative}. Under the data use agreements, neither the extracted cohorts nor synthetic data generated from them are redistributed with this article. The Energy dataset is available from the UCI Machine Learning Repository\cite{candanedo2017uci}, and the Stocks dataset is the daily Google stock price data distributed with TimeGAN\cite{3454287.3454781}.

\section*{Code Availability}

The code for TACTdiff and the evaluation suite is available at \url{https://github.com/nazianafis/TACTdiff}.

\bibliographystyle{jamia}   
\bibliography{citation}

@inproceedings{10.1145/3711896.3737147,
author = {Deng, Bowen and Xu, Chang and Li, Hao and Huang, Yu-hao and Hou, Min and Bian, Jiang},
title = {TarDiff: Target-Oriented Diffusion Guidance for Synthetic Electronic Health Record Time Series Generation},
year = {2025},
isbn = {9798400714542},
publisher = {Association for Computing Machinery},
address = {New York, NY, USA},
url = {https://doi.org/10.1145/3711896.3737147},
doi = {10.1145/3711896.3737147},
booktitle = {Proceedings of the 31st ACM SIGKDD Conference on Knowledge Discovery and Data Mining V.2},
pages = {474–485},
numpages = {12},
location = {Toronto ON, Canada},
series = {KDD '25}
}

@inproceedings{inproceedings,
  author    = {Naseer, Ahmed Ammar and Walker, Benjamin and Landon, Christopher and Ambrosy, Andrew and Fudim, Marat and Wysham, Nicholas and Toro, Botros and Swaminathan, Sumanth and Lyons, Terry},
  title     = {{ScoEHR}: Generating Synthetic Electronic Health Records using Continuous-time Diffusion Models},
  booktitle = {Proceedings of the 8th Machine Learning for Healthcare Conference},
  series    = {Proceedings of Machine Learning Research},
  volume    = {219},
  pages     = {489--508},
  publisher = {PMLR},
  year      = {2023}
}

@article{van2024synthetic,
  title={Synthetic data in biomedicine via generative artificial intelligence},
  author={van Breugel, Boris and Liu, Tennison and Oglic, Dino and van der Schaar, Mihaela},
  journal={Nature Reviews Bioengineering},
  volume={2},
  number={12},
  pages={991--1004},
  year={2024},
  publisher={Nature Publishing Group UK London}
}

@article{ibrahim2025generative,
  title={Generative AI for synthetic data across multiple medical modalities: A systematic review of recent developments and challenges},
  author={Ibrahim, Mahmoud and Al Khalil, Yasmina and Amirrajab, Sina and Sun, Chang and Breeuwer, Marcel and Pluim, Josien and Elen, Bart and Ertaylan, G{\"o}khan and Dumontier, Michel},
  journal={Computers in biology and medicine},
  volume={189},
  pages={109834},
  year={2025},
  publisher={Elsevier}
}

@article{li2023generating,
  title={Generating synthetic mixed-type longitudinal electronic health records for artificial intelligent applications},
  author={Li, Jin and Cairns, Benjamin J and Li, Jingsong and Zhu, Tingting},
  journal={NPJ digital medicine},
  volume={6},
  number={1},
  pages={98},
  year={2023},
  publisher={Nature Publishing Group UK London}
}

@article{yoon2023ehr,
  title={EHR-Safe: generating high-fidelity and privacy-preserving synthetic electronic health records},
  author={Yoon, Jinsung and Mizrahi, Michel and Ghalaty, Nahid Farhady and Jarvinen, Thomas and Ravi, Ashwin S and Brune, Peter and Kong, Fanyu and Anderson, Dave and Lee, George and Meir, Arie and others},
  journal={NPJ digital medicine},
  volume={6},
  number={1},
  pages={141},
  year={2023},
  publisher={Nature Publishing Group UK London}
}

@inproceedings{rasul2021autoregressive,
  title={Autoregressive denoising diffusion models for multivariate probabilistic time series forecasting},
  author={Rasul, Kashif and Seward, Calvin and Schuster, Ingmar and Vollgraf, Roland},
  booktitle={International conference on machine learning},
  pages={8857--8868},
  year={2021},
  organization={PMLR}
}

@misc{yuan2024diffusionts,
  title        = {Diffusion-{TS}: Interpretable Diffusion for General Time Series Generation},
  author       = {Yuan, Xinyu and Qiao, Yan},
  howpublished = {The Twelfth International Conference on Learning Representations (ICLR)},
  year      = {2024}
}

@inproceedings{feng2024latent,
  title={Latent diffusion transformer for probabilistic time series forecasting},
  author={Feng, Shibo and Miao, Chunyan and Zhang, Zhong and Zhao, Peilin},
  booktitle={Proceedings of the AAAI Conference on Artificial Intelligence},
  volume={38},
  number={11},
  pages={11979--11987},
  year={2024}
}

@article{loni2025review,
  title={A review on generative AI models for synthetic medical text, time series, and longitudinal data},
  author={Loni, Mohammad and Poursalim, Fatemeh and Asadi, Mehdi and Gharehbaghi, Arash},
  journal={npj Digital Medicine},
  volume={8},
  number={1},
  pages={281},
  year={2025},
  publisher={Nature Publishing Group UK London}
}

@article{hernandez2022synthetic,
  title={Synthetic data generation for tabular health records: A systematic review},
  author={Hernandez, Mikel and Epelde, Gorka and Alberdi, Ane and Cilla, Rodrigo and Rankin, Debbie},
  journal={Neurocomputing},
  volume={493},
  pages={28--45},
  year={2022},
  publisher={Elsevier}
}

@article{yang2026survey,
  title={A survey on diffusion models for time series and spatio-temporal data},
  author={Yang, Yiyuan and Jin, Ming and Wen, Haomin and Zhang, Chaoli and Liang, Yuxuan and Ma, Lintao and Wang, Yi and Liu, Chenghao and Yang, Bin and Xu, Zenglin and others},
  journal={ACM Computing Surveys},
  volume={58},
  number={8},
  pages={1--39},
  year={2026},
  publisher={ACM New York, NY}
}

@article{marchesi2025generative,
  title={Generative AI mitigates representation bias and improves model fairness through synthetic health data},
  author={Marchesi, Raffaele and Micheletti, Nicolo and I-Hsien Kuo, Nicholas and Barbieri, Sebastiano and Jurman, Giuseppe and Osmani, Venet},
  journal={PLOS Computational Biology},
  volume={21},
  number={5},
  pages={e1013080},
  year={2025},
  publisher={Public Library of Science San Francisco, CA USA}
}

@misc{pollard2019eicuphysionet,
  title        = {{eICU} Collaborative Research Database (version 2.0)},
  author       = {Pollard, Tom and Johnson, Alistair and Raffa, Jesse and Celi, Leo Anthony and Badawi, Omar and Mark, Roger},
  howpublished = {PhysioNet. doi:10.13026/C2WM1R},
  year         = {2019},
  doi          = {10.13026/C2WM1R}
}

@article{pollard2018eicu,
  title={The eICU Collaborative Research Database, a freely available multi-center database for critical care research},
  author={Pollard, Tom J and Johnson, Alistair EW and Raffa, Jesse D and Celi, Leo A and Mark, Roger G and Badawi, Omar},
  journal={Scientific data},
  volume={5},
  number={1},
  pages={180178},
  year={2018},
  publisher={Nature Publishing Group}
}

@article{komorowski2018artificial,
  title={The artificial intelligence clinician learns optimal treatment strategies for sepsis in intensive care},
  author={Komorowski, Matthieu and Celi, Leo A and Badawi, Omar and Gordon, Anthony C and Faisal, A Aldo},
  journal={Nature medicine},
  volume={24},
  number={11},
  pages={1716--1720},
  year={2018},
  publisher={Nature Publishing Group US New York}
}

@article{chawla2002smote,
  title={SMOTE: synthetic minority over-sampling technique},
  author={Chawla, Nitesh V and Bowyer, Kevin W and Hall, Lawrence O and Kegelmeyer, W Philip},
  journal={Journal of artificial intelligence research},
  volume={16},
  pages={321--357},
  year={2002}
}

@article{tian2024reliable,
  title   = {Reliable generation of privacy-preserving synthetic electronic health record time series via diffusion models},
  author  = {Tian, Muhang and Chen, Bernie and Guo, Allan and Jiang, Shiyi and Zhang, Anru R.},
  journal = {Journal of the American Medical Informatics Association},
  volume  = {31},
  number  = {11},
  pages   = {2529--2539},
  year    = {2024},
  doi     = {10.1093/jamia/ocae229}
}

@inproceedings{3454287.3454781,
  author    = {Yoon, Jinsung and Jarrett, Daniel and van der Schaar, Mihaela},
  title     = {Time-series Generative Adversarial Networks},
  booktitle = {Advances in Neural Information Processing Systems},
  volume    = {32},
  pages     = {5508--5518},
  publisher = {Curran Associates, Inc.},
  year      = {2019}
}

@article{nafis2025criticalarxiv,
  title   = {Critical challenges and guidelines in evaluating synthetic tabular data: a systematic review},
  author  = {Nafis, Nazia and Esnaola, Inaki and Martinez-Perez, Alvaro and Villa-Uriol, Maria-Cruz and Osmani, Venet},
  journal = {ACM Comput Surv},
  year    = {2026},
  note    = {In press}
}

@inproceedings{lin2020doppelganger,
  title     = {Using {GANs} for Sharing Networked Time Series Data: Challenges, Initial Promise, and Open Questions},
  author    = {Lin, Zinan and Jain, Alankar and Wang, Chen and Fanti, Giulia and Sekar, Vyas},
  booktitle = {Proceedings of the ACM Internet Measurement Conference (IMC '20)},
  pages     = {464--483},
  year      = {2020},
  publisher = {Association for Computing Machinery},
  doi       = {10.1145/3419394.3423643}
}

@article{johnson2016mimic,
  title   = {{MIMIC-III}, a freely accessible critical care database},
  author  = {Johnson, Alistair E. W. and Pollard, Tom J. and Shen, Lu and Lehman, Li-wei H. and Feng, Mengling and Ghassemi, Mohammad and Moody, Benjamin and Szolovits, Peter and Celi, Leo Anthony and Mark, Roger G.},
  journal = {Scientific Data},
  volume  = {3},
  pages   = {160035},
  year    = {2016},
  doi     = {10.1038/sdata.2016.35}
}

@misc{johnson2016mimicphysionet,
  title        = {{MIMIC-III} Clinical Database (version 1.4)},
  author       = {Johnson, Alistair and Pollard, Tom and Mark, Roger},
  howpublished = {PhysioNet. doi:10.13026/C2XW26},
  year         = {2016},
  doi          = {10.13026/C2XW26}
}

@article{goldberger2000physionet,
  title   = {{PhysioBank}, {PhysioToolkit}, and {PhysioNet}: components of a new research resource for complex physiologic signals},
  author  = {Goldberger, Ary L. and Amaral, Luis A. N. and Glass, Leon and Hausdorff, Jeffrey M. and Ivanov, Plamen Ch. and Mark, Roger G. and Mietus, Joseph E. and Moody, George B. and Peng, Chung-Kang and Stanley, H. Eugene},
  journal = {Circulation},
  volume  = {101},
  number  = {23},
  pages   = {e215--e220},
  year    = {2000},
  doi     = {10.1161/01.CIR.101.23.e215}
}

@article{candanedo2017data,
  title   = {Data driven prediction models of energy use of appliances in a low-energy house},
  author  = {Candanedo, Luis M. and Feldheim, V{\'e}ronique and Deramaix, Dominique},
  journal = {Energy and Buildings},
  volume  = {140},
  pages   = {81--97},
  year    = {2017},
  doi     = {10.1016/j.enbuild.2017.01.083}
}

@misc{candanedo2017uci,
  title        = {Appliances Energy Prediction [dataset]},
  author       = {Candanedo, Luis},
  howpublished = {UCI Machine Learning Repository. doi:10.24432/C5VC8G},
  year         = {2017},
  doi          = {10.24432/C5VC8G}
}

@article{yale2020generation,
  title={Generation and evaluation of privacy preserving synthetic health data},
  author={Yale, Andrew and Dash, Saloni and Dutta, Ritik and Guyon, Isabelle and Pavao, Adrien and Bennett, Kristin P},
  journal={Neurocomputing},
  volume={416},
  pages={244--255},
  year={2020},
  publisher={Elsevier}
}

@article{adams2025fidelity,
  title={On the fidelity versus privacy and utility trade-off of synthetic patient data},
  author={Adams, Tim and Birkenbihl, Colin and Otte, Karen and Ng, Hwei Geok and Rieling, Jonas Adrian and N{\"a}her, Anatol-Fiete and Sax, Ulrich and Prasser, Fabian and Fr{\"o}hlich, Holger},
  journal={iScience},
  volume={28},
  number={5},
  year={2025},
  publisher={Elsevier}
}

@article{li1999default,
  title   = {On default correlation: a copula function approach},
  author  = {Li, David X.},
  journal = {J Fixed Income},
  volume  = {9},
  number  = {4},
  pages   = {43--54},
  year    = {2000},
  doi     = {10.3905/jfi.2000.319253}
}

@article{schuster1997bidirectional,
  title   = {Bidirectional recurrent neural networks},
  author  = {Schuster, Mike and Paliwal, Kuldip K.},
  journal = {IEEE Trans Signal Process},
  volume  = {45},
  number  = {11},
  pages   = {2673--2681},
  year    = {1997},
  doi     = {10.1109/78.650093}
}

@article{karl1894contributions,
  title={Contributions to the mathematical theory of evolution},
  author={Pearson, Karl},
  journal={Philosophical Transactions of the Royal Society of London},
  number={1894},
  pages={71--110},
  year={1894}
}

@article{mccullagh1980regression,
  title={Regression models for ordinal data},
  author={McCullagh, Peter},
  journal={Journal of the Royal Statistical Society: Series B (Methodological)},
  volume={42},
  number={2},
  pages={109--127},
  year={1980},
  publisher={Wiley Online Library}
}

@article{vaserstein1969markov,
  title={Markov processes over denumerable products of spaces, describing large systems of automata},
  author={Vaserstein, Leonid Nisonovich},
  journal={Problemy Peredachi Informatsii},
  volume={5},
  number={3},
  pages={64--72},
  year={1969},
  publisher={Russian Academy of Sciences, Branch of Informatics, Computer Equipment and~…}
}

@article{kolmogorov1933sulla,
  title={Sulla determinazione empirica di una legge di distribuzione},
  author={Kolmogorov, Andrey Nikolaevich},
  journal={Giornale dell'Istituto Italiano degli Attuari},
  volume={4},
  pages={83--91},
  year={1933}
}

@inproceedings{shokri2017membership,
  title={Membership inference attacks against machine learning models},
  author={Shokri, Reza and Stronati, Marco and Song, Congzheng and Shmatikov, Vitaly},
  booktitle={2017 IEEE Symposium on Security and Privacy (SP)},
  pages={3--18},
  year={2017},
  organization={IEEE}
}

@inproceedings{cho2014learning,
  title={Learning Phrase Representations using {RNN} Encoder--Decoder for Statistical Machine Translation},
  author={Cho, Kyunghyun and van Merri{\"e}nboer, Bart and Gulcehre, Caglar and Bahdanau, Dzmitry and Bougares, Fethi and Schwenk, Holger and Bengio, Yoshua},
  booktitle={Proceedings of the 2014 Conference on Empirical Methods in Natural Language Processing ({EMNLP})},
  pages={1724--1734},
  year={2014}
}


\onecolumn
{\noindent\textbf{\Large Supplementary Material}\par\vspace{4pt}{\large\textbf{TACTdiff: Type-Aware Conditional Temporal Diffusion for Synthetic Clinical Data}}\par\vspace{4pt}Nazia Nafis, Raffaele Marchesi, Alvaro Martinez-Perez, Maria-Cruz Villa-Uriol and Venet Osmani\par\vspace{1.2em}}
\appendix
\setcounter{table}{0}
\renewcommand{\thetable}{A\arabic{table}}
\setcounter{figure}{0}
\renewcommand{\thefigure}{A\arabic{figure}}

\section*{Appendix A: Qualitative Results}

The figures in this appendix show one run (seed 42) of every method. t-SNE projections of the clinical datasets are in Figure~2 of the main text, the autocorrelation functions and marginal densities of six Sepsis features are in Figure~3, and the Sepsis Kendall correlation matrices are in Figure~4.

\textbf{Summary.} On the clinical datasets, TACTdiff's marginal densities and autocorrelation functions follow the real ones most closely. TimeDiff's densities are often narrower or shifted, and its autocorrelation decays too fast. TimeGAN, DoppelGANger and CA-GAN introduce spurious correlations, modes or temporal patterns.

\begin{figure*}[!tbp]
    \centering
    \includegraphics[width=0.8\textwidth]{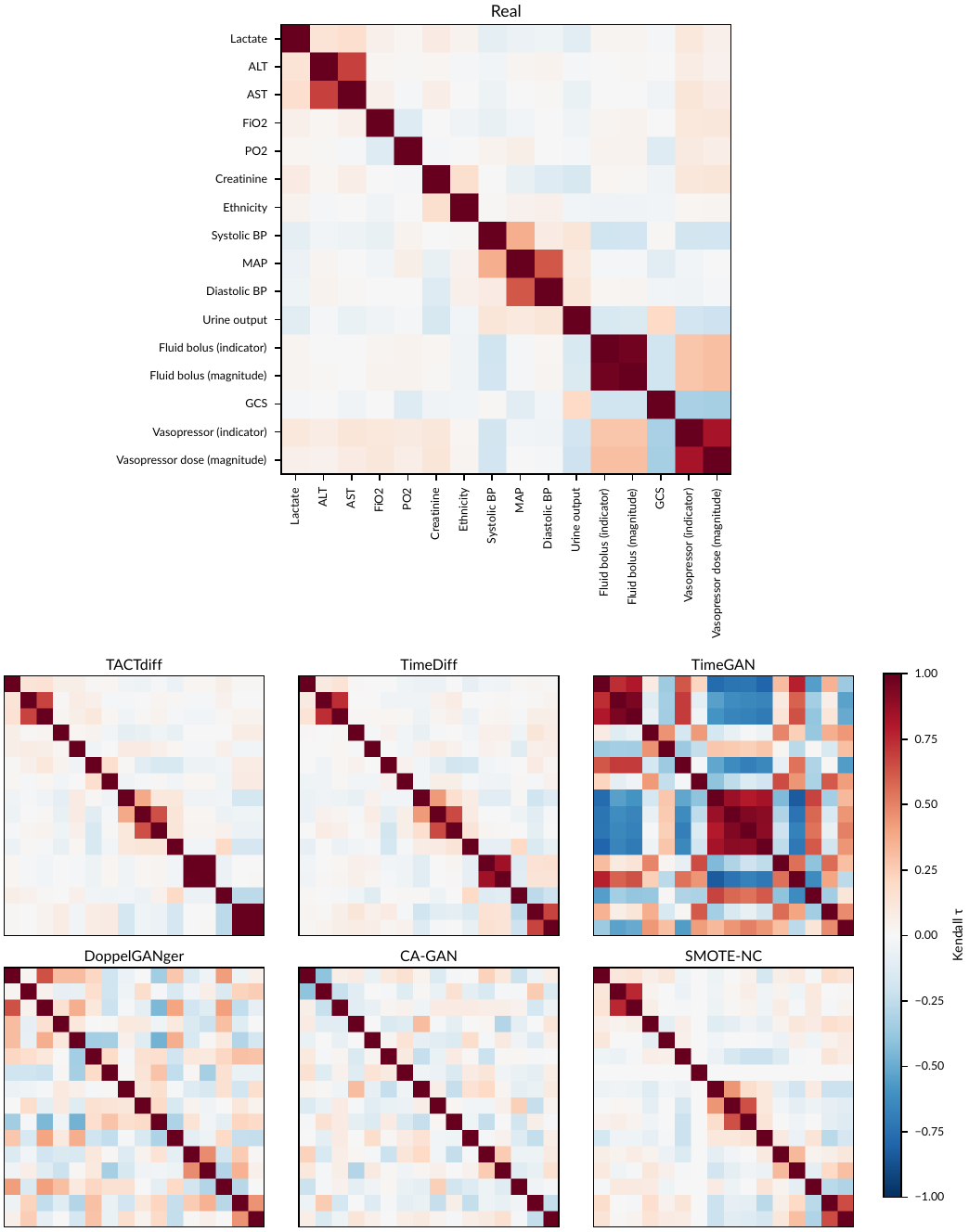}
    \caption{Kendall rank-correlation matrices of the real data and each method's synthetic data, Hypotension cohort (one run).}
    \label{fig::kendall_hypo}
\end{figure*}

\begin{figure*}[!tbp]
    \centering
    \includegraphics[width=0.8\textwidth]{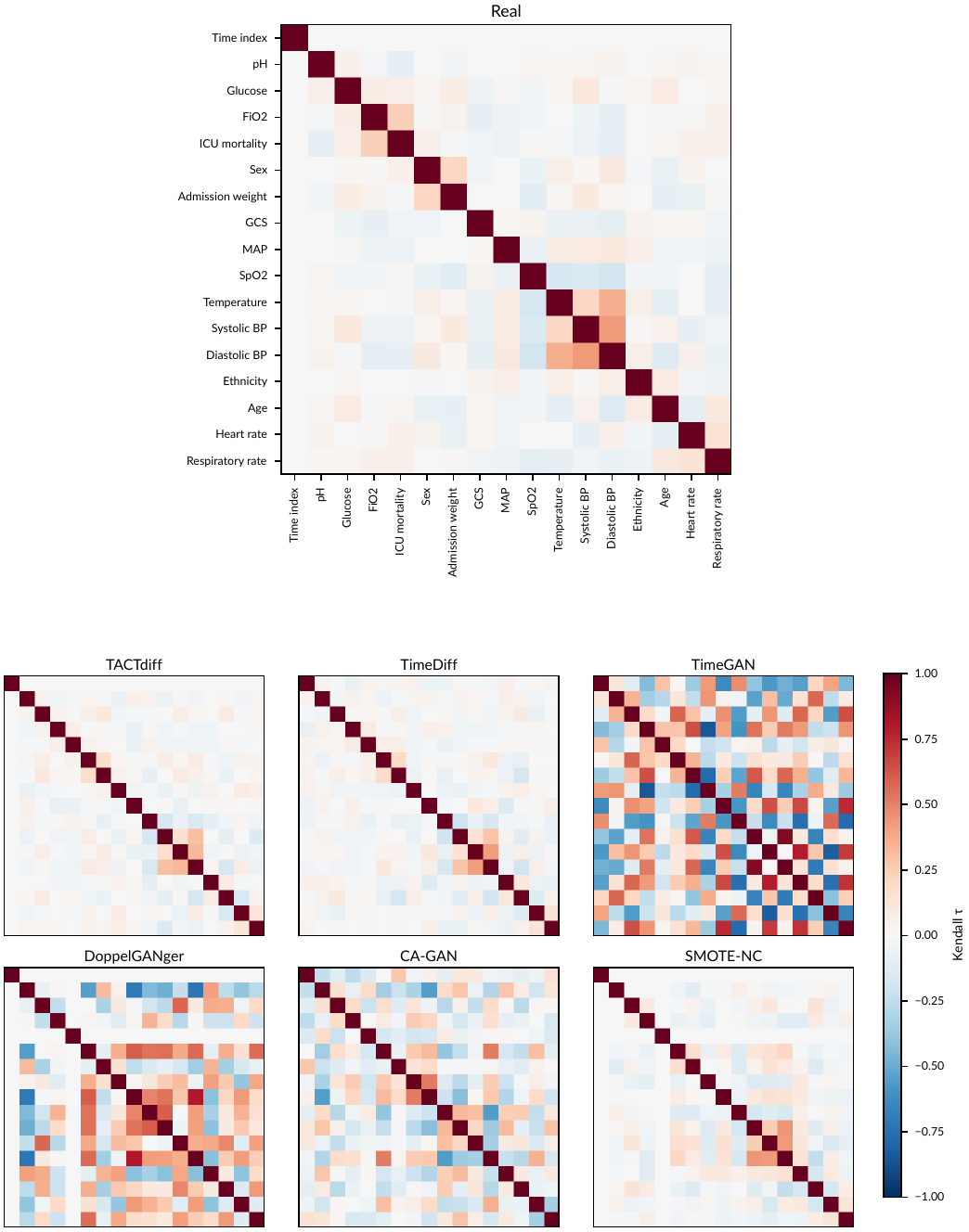}
    \caption{Kendall rank-correlation matrices of the real data and each method's synthetic data, eICU cohort (one run).}
    \label{fig::kendall_eicu}
\end{figure*}

\textbf{Kendall correlation matrices} show the pairwise rank correlations between features on the clinical datasets (Sepsis: Figure~4 of the main text; Hypotension and eICU: Figures~\ref{fig::kendall_hypo} and \ref{fig::kendall_eicu}). TACTdiff reproduces the main correlation blocks on all three, such as ALT--AST and the blood-pressure block on Hypotension, and the temperature--blood-pressure block on eICU. Two differences are visible. On Hypotension, each treatment flag and its dose are perfectly concordant in TACTdiff's data ($\tau \approx 1$, against 0.8--0.95 in the real data). This is because the structural consistency rule makes the dose agree with the sampled flag. The weak correlations between the two treatments are also not reproduced. On eICU, where the real correlations are weak overall, TACTdiff's are slightly weaker still. TimeDiff also matches the main blocks. TimeGAN introduces strong spurious positive and negative correlations on all three datasets, and CA-GAN's matrices show scattered correlations unrelated to the real structure. DoppelGANger also introduces spurious correlations, most visibly on eICU, where sex and the vital signs become correlated with one another.

\begin{figure*}[!tbp]
    \centering
    \includegraphics[width=1\textwidth]{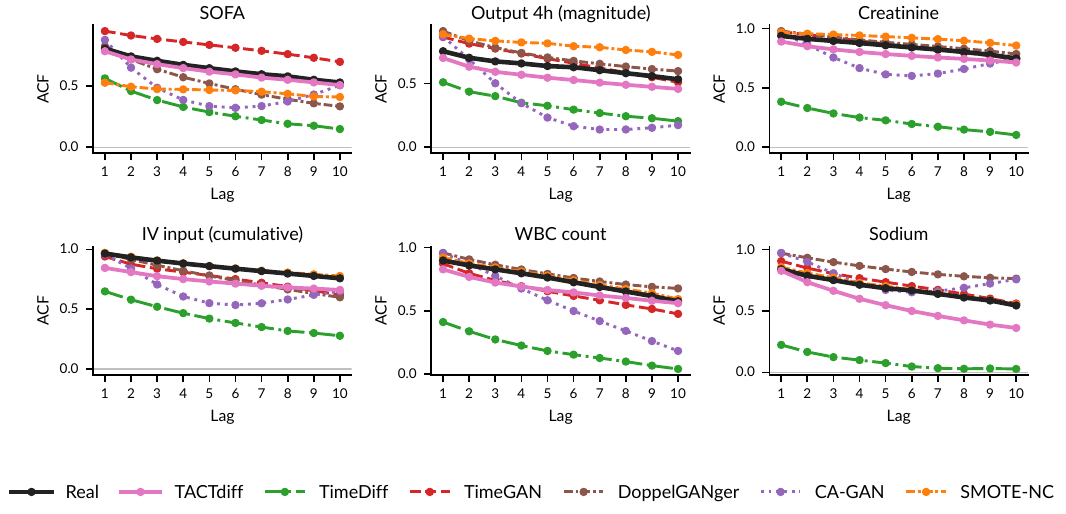}
    \caption{Autocorrelation functions (lags 1--10) of the real data and each method's synthetic data for six features, Sepsis cohort (one run); a lag is 4 hours.}
    \label{fig::acf_mimic}
\end{figure*}

\begin{figure*}[!tbp]
    \centering
    \includegraphics[width=1\textwidth]{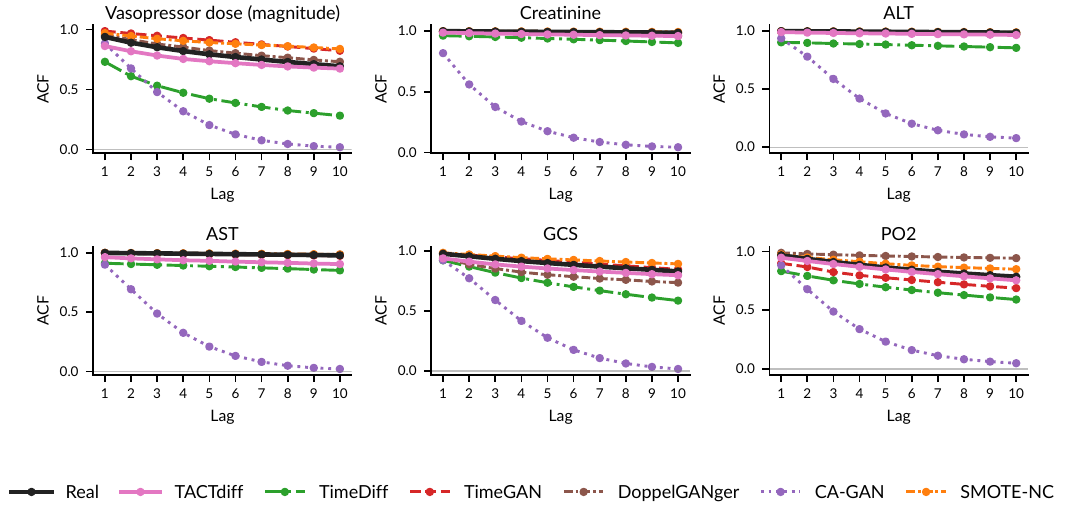}
    \caption{Autocorrelation functions (lags 1--10) of the real data and each method's synthetic data for six features, Hypotension cohort (one run); a lag is 1 hour.}
    \label{fig::acf_hypo}
\end{figure*}

\begin{figure*}[!tbp]
    \centering
    \includegraphics[width=1\textwidth]{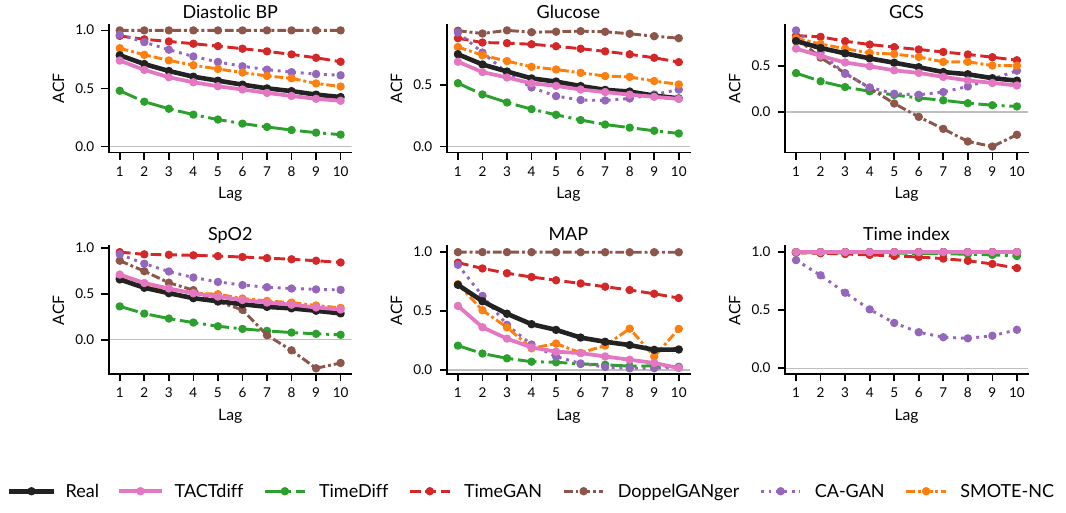}
    \caption{Autocorrelation functions (lags 1--10) of the real data and each method's synthetic data for six features, eICU cohort (one run); a lag is 15 minutes.}
    \label{fig::acf_eicu}
\end{figure*}

\textbf{Autocorrelation functions} (Figures~\ref{fig::acf_mimic}--\ref{fig::acf_eicu}) are shown for six dynamic features over lags 1--10. We chose features whose autocorrelation stays non-negative at every lag for the real data and for every method except DoppelGANger. TACTdiff's autocorrelation follows the shape of the real decay, usually slightly below the real curve. The largest gaps are sodium on Sepsis and mean arterial pressure on eICU, where it falls off faster than in the real data. TimeDiff's autocorrelation is well below the real curve at every lag on all three datasets. TimeGAN's is often too high and decays too slowly (for example, SOFA on Sepsis and every feature shown for eICU). CA-GAN's curves fall steeply and then rise again, a pattern absent from the real data, and SMOTE-NC's are often too persistent. DoppelGANger's sequences are close to constant for some eICU features, with autocorrelation near 1 for diastolic blood pressure, mean arterial pressure and glucose. For others (GCS and SpO$_2$), its autocorrelation turns negative, which never happens in the real data.

\begin{figure*}[!tbp]
    \centering
    \includegraphics[width=1\textwidth]{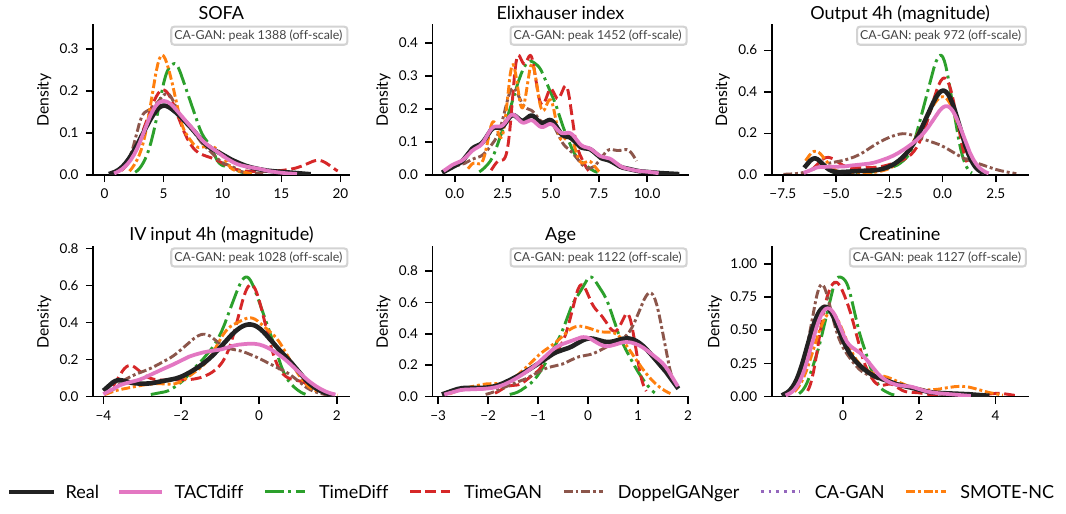}
    \caption{Marginal densities of the real data and each method's synthetic data for six features, Sepsis cohort (one run). The vertical axis is clipped at five times the real density's peak, and curves beyond it are annotated with their peak value.}
    \label{fig::kde_mimic}
\end{figure*}

\begin{figure*}[!tbp]
    \centering
    \includegraphics[width=1\textwidth]{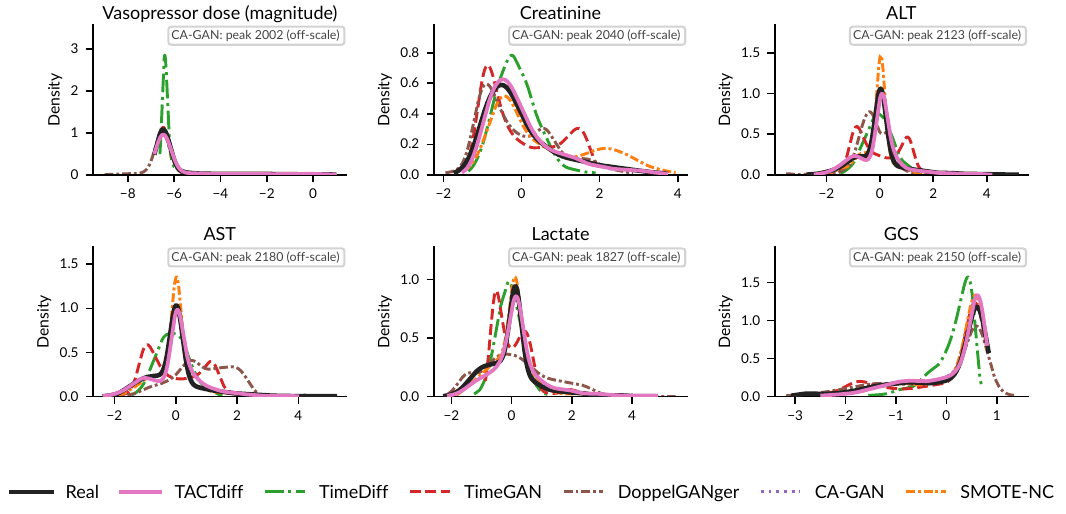}
    \caption{Marginal densities of the real data and each method's synthetic data for six features, Hypotension cohort (one run). Vertical axis clipped as in Figure~\ref{fig::kde_mimic}.}
    \label{fig::kde_hypo}
\end{figure*}

\begin{figure*}[!tbp]
    \centering
    \includegraphics[width=1\textwidth]{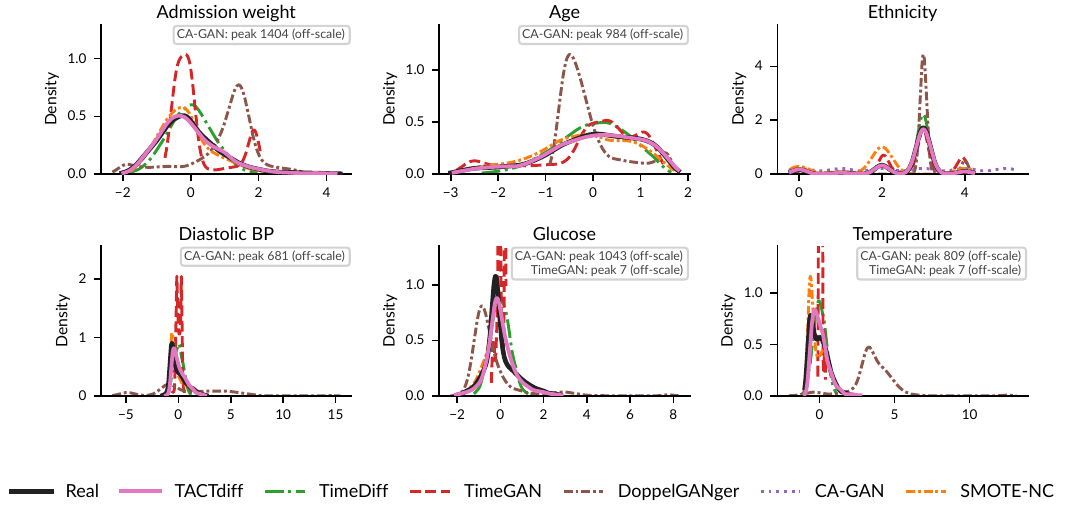}
    \caption{Marginal densities of the real data and each method's synthetic data for six features, eICU cohort (one run). Vertical axis clipped as in Figure~\ref{fig::kde_mimic}.}
    \label{fig::kde_eicu}
\end{figure*}

\begin{figure*}[!tbp]
    \centering
    \includegraphics[width=1\textwidth]{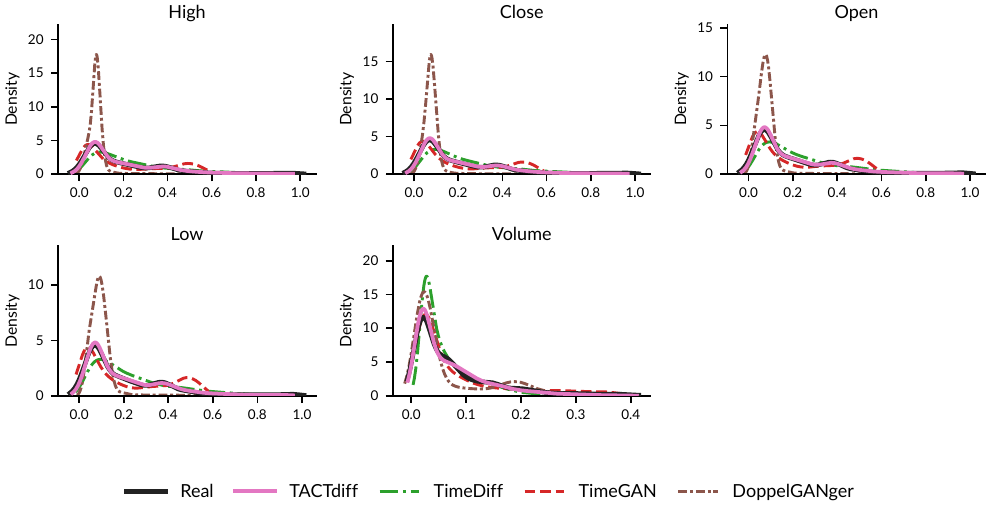}
    \caption{Marginal densities of the real data and each method's synthetic data for five features, Stocks dataset (one run). Vertical axis clipped as in Figure~\ref{fig::kde_mimic}.}
    \label{fig::kde_stock}
\end{figure*}

\begin{figure*}[!tbp]
    \centering
    \includegraphics[width=1\textwidth]{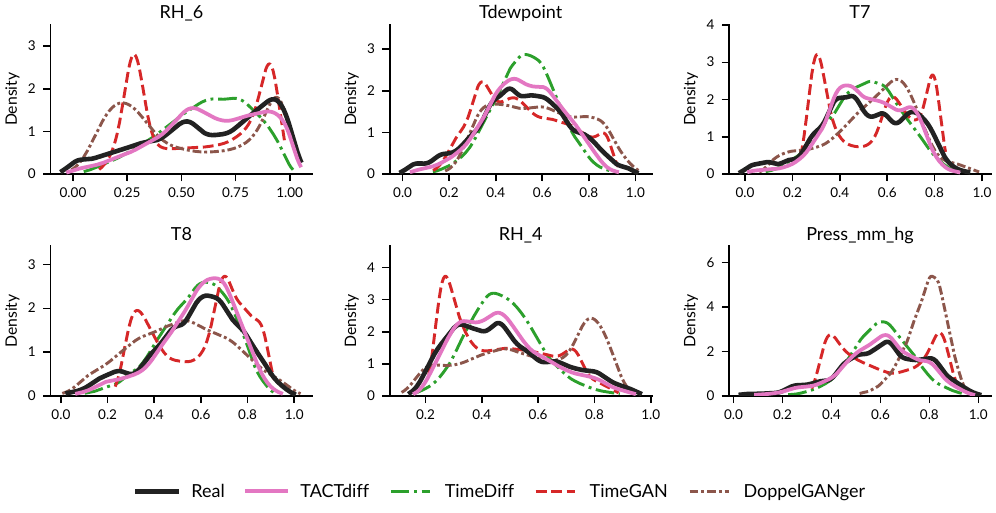}
    \caption{Marginal densities of the real data and each method's synthetic data for six features, Energy dataset (one run). Vertical axis clipped as in Figure~\ref{fig::kde_mimic}.}
    \label{fig::kde_energy}
\end{figure*}

\textbf{Marginal densities} (Figures~\ref{fig::kde_mimic}--\ref{fig::kde_energy}) are shown for six features per dataset (five on Stocks). TACTdiff's densities are the closest to the real ones in most panels, including skewed and multi-modal features (for example, Elixhauser score on Sepsis, ALT and AST on Hypotension, and all price features on Stocks). Where it deviates, it smooths sharp or closely spaced modes into a single broader peak (diastolic blood pressure and temperature on eICU; T7 and RH\_6 on Energy). It also slightly under-represents the extreme tails on Energy. TimeDiff's densities are often too narrow or shifted (for example, vasopressor dose and GCS on Hypotension), and TimeGAN's show spurious extra modes and spikes. DoppelGANger's densities are often shifted or reshaped (for example, age, admission weight and temperature on eICU), and on Stocks its price features collapse into a single narrow peak. CA-GAN's densities collapse to near point masses, with peaks far outside the plotted range (annotated in each panel).

\clearpage

\clearpage

\section*{Appendix B: Fairness and Bias Mitigation Details}

\textbf{Fairness.} Table~\ref{tab:fairness_extra} gives two further fairness metrics under TSTR, alongside the worst-group AUROC in Table~4 of the main text. On Sepsis, TACTdiff has the highest worst-group AUROC of the generative models (0.730 $\pm$ 0.026, against 0.624 for TimeDiff and 0.746 for the real data). It also has the lowest DPD (0.042; real data 0.079, TimeDiff 0.103). TimeGAN has the smallest calibration gap of the ranked models on Sepsis (0.008), but its classifier is weak (worst-group AUROC 0.629), so this is not evidence of better fairness. On Hypotension, TACTdiff's worst-group AUROC (0.785) is above TimeDiff's (0.751) and the real data's (0.738). Its DPD (0.080) is similar to TimeDiff's (0.081) and below the real data's (0.120). TimeDiff has a slightly smaller calibration gap (0.026 vs 0.031), and both are larger than the real data's (0.001). On eICU, TACTdiff and TimeDiff have similar worst-group AUROC (0.684 and 0.678). Both are well below the real data's (0.859), in line with their lower eICU utility. DoppelGANger's worst-group AUROC (0.576, 0.683 and 0.464 on Sepsis, Hypotension and eICU) is below TACTdiff's and TimeDiff's on all three cohorts. SMOTE-NC, whose patients are added to the real training data, has worst-group AUROC close to the real data's. However, its DPD is high on Sepsis and Hypotension (0.195 and 0.150).

\begin{table*}[!tbp]
\centering
\caption{Further fairness metrics (TSTR; mean $\pm$ std over 5 runs; same GRU classifier as Table~3 of the main text). DPD = demographic parity difference, the absolute difference in positive-prediction rate between groups. ECE Gap = $|\mathrm{ECE}_{\mathrm{maj}} - \mathrm{ECE}_{\mathrm{min}}|$, computed from the 5-run means. Lower is better for both, with Real (baseline) as the reference. Bold = best generative model, excluding SMOTE-NC and the scores that Table~3 of the main text identifies as not meaningful. Results show that TACTdiff has the lowest DPD of the generative models on Sepsis and Hypotension, but a larger calibration gap than the real data on all three cohorts.}
\label{tab:fairness_extra}
\footnotesize
\begin{tabular}{llcc}
\toprule
Dataset & Method & DPD $\downarrow$ & ECE Gap $\downarrow$ \\
\midrule
\multirow{7}{*}{Sepsis} & \textit{Real (baseline)} & \textit{0.079 $\pm$ 0.033} & \textit{0.015} \\
 & TACTdiff & \textbf{0.042 $\pm$ 0.032} & 0.027 \\
 & TimeDiff & 0.103 $\pm$ 0.017 & 0.028 \\
 & TimeGAN & 0.059 $\pm$ 0.034 & \textbf{0.008} \\
 & DoppelGANger & 0.175 $\pm$ 0.161 & 0.036 \\
 & CA-GAN & 0.043 $\pm$ 0.017 & 0.007 \\
 & SMOTE-NC & 0.195 $\pm$ 0.037 & 0.009 \\
\midrule
\multirow{7}{*}{Hypo} & \textit{Real (baseline)} & \textit{0.120 $\pm$ 0.034} & \textit{0.001} \\
 & TACTdiff & \textbf{0.080 $\pm$ 0.058} & 0.031 \\
 & TimeDiff & 0.081 $\pm$ 0.039 & \textbf{0.026} \\
 & TimeGAN & 0.256 $\pm$ 0.134 & 0.053 \\
 & DoppelGANger & 0.123 $\pm$ 0.062 & 0.100 \\
 & CA-GAN & 0.080 $\pm$ 0.058 & 0.014 \\
 & SMOTE-NC & 0.150 $\pm$ 0.043 & 0.009 \\
\midrule
\multirow{7}{*}{eICU} & \textit{Real (baseline)} & \textit{0.014 $\pm$ 0.011} & \textit{0.011} \\
 & TACTdiff & 0.068 $\pm$ 0.036 & \textbf{0.035} \\
 & TimeDiff & \textbf{0.058 $\pm$ 0.038} & 0.047 \\
 & TimeGAN & 0.034 $\pm$ 0.022 & 0.013 \\
 & DoppelGANger & 0.064 $\pm$ 0.033 & 0.016 \\
 & CA-GAN & 0.049 $\pm$ 0.026 & 0.002 \\
 & SMOTE-NC & 0.062 $\pm$ 0.055 & 0.040 \\
\bottomrule
\end{tabular}
\end{table*}

\textbf{Bias mitigation.} Table~\ref{tab:bias_detail} describes the minority-only synthetic patients used for bias mitigation (Table~4 of the main text). For each method, it gives their outcome rate and their temporal autocorrelation error against the real minority training patients. It then gives the change in each group's AUROC when these patients are added to the real training data, relative to the classifier trained on the real data alone in the same run. The last columns give the resulting between-group gap and the number of runs in which either group's AUROC fell.

\begin{table*}[!tbp]
\centering
\caption{Bias mitigation in detail (mean $\pm$ std over 5 runs). \textbf{Added patients}: outcome rate of the minority-only synthetic patients, and their temporal autocorrelation error (Minority TAE) against the real minority training patients; the Real (baseline) row gives the real minority training patients. \textbf{Effect}: change in each group's AUROC when these patients are added to the real training data, relative to the classifier trained on the real data alone in the same run (positive = better), and the between-group gap $|\mathrm{AUROC}_{\mathrm{maj}} - \mathrm{AUROC}_{\mathrm{min}}|$ after augmentation (Real (baseline) row: before). Lowered = number of runs (of 5) in which either group's AUROC fell by more than 0.005. The disadvantaged group is the majority on Sepsis and eICU and the minority on Hypotension. Filtered = minority patients obtained by filtering an unconditional model's output by generated group. Bold = best generative model (outcome rate closest to the real rate; lowest Minority TAE; most favourable $\Delta$AUROC for the disadvantaged group). $^\dagger$SMOTE-NC interpolates between real minority patients and is not ranked. $^\ddagger$Real minority test patients scored against the real minority training patients, the value a perfect generator would reach at this sample size. Results show that TACTdiff's added patients have realistic outcome rates and the lowest temporal autocorrelation error of the generative models.}
\label{tab:bias_detail}
\footnotesize
\setlength{\tabcolsep}{4pt}
\begin{adjustbox}{max width=\textwidth}
\begin{tabular}{llcc@{\hspace{12pt}}cccc}
\toprule
 & & \multicolumn{2}{c}{Added patients} & \multicolumn{4}{c}{Effect of augmentation} \\
\cmidrule(lr){3-4}\cmidrule(lr){5-8}
Dataset & Training data & Outcome rate & Minority TAE $\downarrow$ & $\Delta$AUROC (Maj.) & $\Delta$AUROC (Min.) & Gap & Lowered \\
\midrule
\multirow{6}{*}{Sepsis} & \textit{Real (baseline)} & \textit{0.257} & \textit{0.049}$^\ddagger$ & --- & --- & \textit{0.024 $\pm$ 0.007} & --- \\
 & + TACTdiff & 0.286 $\pm$ 0.031 & \textbf{0.098 $\pm$ 0.005} & 0.010 $\pm$ 0.009 & 0.005 $\pm$ 0.023 & 0.023 $\pm$ 0.014 & 2 \\
 & + TimeDiff (filtered) & \textbf{0.257 $\pm$ 0.015} & 0.383 $\pm$ 0.005 & $-$0.010 $\pm$ 0.010 & $-$0.027 $\pm$ 0.013 & 0.013 $\pm$ 0.011 & 5 \\
 & + DoppelGANger (filtered) & 0.262 $\pm$ 0.166 & 0.209 $\pm$ 0.036 & 0.004 $\pm$ 0.014 & 0.001 $\pm$ 0.019 & 0.021 $\pm$ 0.011 & 3 \\
 & + CA-GAN & 0.000 & 0.441 $\pm$ 0.047 & \textbf{0.011 $\pm$ 0.009} & $-$0.012 $\pm$ 0.021 & 0.007 $\pm$ 0.007 & 3 \\
 & + SMOTE-NC$^\dagger$ & 0.106 $\pm$ 0.005 & 0.051 $\pm$ 0.001 & $-$0.000 $\pm$ 0.013 & $-$0.025 $\pm$ 0.043 & 0.030 $\pm$ 0.025 & 5 \\
\midrule
\multirow{6}{*}{Hypo} & \textit{Real (baseline)} & \textit{0.216} & \textit{0.023}$^\ddagger$ & --- & --- & \textit{0.108 $\pm$ 0.019} & --- \\
 & + TACTdiff & 0.246 $\pm$ 0.036 & \textbf{0.086 $\pm$ 0.004} & 0.003 $\pm$ 0.012 & \textbf{0.044 $\pm$ 0.018} & 0.067 $\pm$ 0.029 & 1 \\
 & + TimeDiff (filtered) & 0.252 $\pm$ 0.008 & 0.239 $\pm$ 0.003 & $-$0.003 $\pm$ 0.010 & 0.032 $\pm$ 0.021 & 0.073 $\pm$ 0.021 & 2 \\
 & + DoppelGANger (filtered) & \textbf{0.241 $\pm$ 0.066} & 0.088 $\pm$ 0.015 & $-$0.011 $\pm$ 0.021 & 0.016 $\pm$ 0.025 & 0.082 $\pm$ 0.020 & 2 \\
 & + CA-GAN & 0.000 & 0.431 $\pm$ 0.014 & 0.005 $\pm$ 0.010 & 0.031 $\pm$ 0.029 & 0.082 $\pm$ 0.013 & 1 \\
 & + SMOTE-NC$^\dagger$ & 0.091 $\pm$ 0.004 & 0.031 $\pm$ 0.002 & $-$0.003 $\pm$ 0.011 & $-$0.035 $\pm$ 0.058 & 0.140 $\pm$ 0.053 & 5 \\
\midrule
\multirow{6}{*}{eICU} & \textit{Real (baseline)} & \textit{0.014} & \textit{0.046}$^\ddagger$ & --- & --- & \textit{0.037 $\pm$ 0.024} & --- \\
 & + TACTdiff & \textbf{0.012 $\pm$ 0.004} & \textbf{0.037 $\pm$ 0.001} & \textbf{$-$0.005 $\pm$ 0.040} & $-$0.012 $\pm$ 0.053 & 0.047 $\pm$ 0.026 & 4 \\
 & + TimeDiff (filtered) & 0.017 $\pm$ 0.005 & 0.185 $\pm$ 0.007 & $-$0.021 $\pm$ 0.026 & $-$0.014 $\pm$ 0.025 & 0.044 $\pm$ 0.017 & 4 \\
 & + DoppelGANger (filtered) & 0.002 $\pm$ 0.004 & 0.331 $\pm$ 0.070 & $-$0.049 $\pm$ 0.053 & $-$0.034 $\pm$ 0.075 & 0.052 $\pm$ 0.037 & 5 \\
 & + CA-GAN & 0.000 & 0.382 $\pm$ 0.031 & $-$0.013 $\pm$ 0.040 & $-$0.015 $\pm$ 0.049 & 0.035 $\pm$ 0.003 & 3 \\
 & + SMOTE-NC$^\dagger$ & 0.000 & 0.105 $\pm$ 0.004 & $-$0.016 $\pm$ 0.031 & $-$0.035 $\pm$ 0.064 & 0.027 $\pm$ 0.013 & 4 \\
\bottomrule
\end{tabular}
\end{adjustbox}
\end{table*}

\textbf{Bias mitigation by the baselines.} CA-GAN narrows the Sepsis gap to 0.007 by raising majority-group AUROC (+0.011) while lowering minority-group AUROC ($-$0.012). On Hypotension, it raises minority-group AUROC (+0.031; gap 0.082), although none of its synthetic minority patients has a positive outcome. SMOTE-NC lowers minority-group AUROC on all three cohorts ($-$0.025, $-$0.035 and $-$0.035) and widens the Hypotension gap to 0.140. Filtered DoppelGANger leaves Sepsis essentially unchanged and gives a smaller minority gain than TACTdiff on Hypotension (+0.016; gap 0.082). On eICU, it lowers both groups' AUROC (majority $-$0.049, minority $-$0.034). TimeGAN is not included in the augmentation experiment, because it generates too few minority patients to fill the minority group (none in four of five Sepsis runs). The outcome rates of the added patients also differ (Table~\ref{tab:bias_detail}). CA-GAN's added patients have no positive outcomes on any cohort. SMOTE-NC's have less than half the real outcome rate on Sepsis and Hypotension and none on eICU, and DoppelGANger's have almost none on eICU (0.002).

\section*{Appendix C: Ablation Experiments}

Table~\ref{tab:ablation} compares the full model with variants that remove its components. Each variant is run five times, with the same seeds and evaluation as the main results. The table reports distributional and temporal fidelity on all five datasets and, on the clinical datasets, downstream utility (TSTR AUROC with the GRU classifier described in Appendix~E). Figure~6 of the main text shows the key comparisons on the clinical datasets.

All variants keep the BiLSTM autoencoder and the transformer denoiser. \emph{Without type-aware decoding}, every variable is decoded by a single Gaussian output head, and discrete values are rounded to valid codes; the autoencoder and the diffusion model are retrained. \emph{Without coupled sampling} uses the full model's trained networks but draws mixture components and within-component noise independently at each timestep ($\rho = 0$). \emph{Without coupled sampling or frequency standardisation} also replaces the frequency-domain standardisation with a per-channel standardisation and an unweighted loss. Its diffusion model is retrained on the full model's autoencoder.

Besides the main fidelity metrics, the table reports the lag-1 autocorrelation error of the continuous features and the predictive score. The predictive score is the mean absolute error of a next-step GRU trained on synthetic and tested on real sequences, as introduced with TimeGAN. The text also reports the total-variation distance between real and synthetic value frequencies of the binary features (excluding the conditioning attribute), and the synthetic outcome rate.

\textbf{Type-aware decoding} matters most for binary variables and outcomes. Without it, the binary features of Sepsis are reproduced less faithfully (total-variation distance 0.073 vs 0.020). The share of Hypotension patients ever receiving vasopressors falls from 0.233 to 0.099 (real 0.218), and eICU deaths almost disappear (0.3\% vs 1.9\%; real 1.8\%). The continuous features are not reproduced worse. Without type-aware decoding, their Wasserstein distance is slightly higher on Sepsis (0.080 vs 0.073) and lower on Hypotension and eICU, because the copula transform already maps them to near-Gaussian marginals. Downstream AUROC is less affected (Sepsis 0.725 vs 0.742; Hypotension 0.797 vs 0.798). This is because AUROC depends only on how patients are ranked, and the classifier weights the classes to balance them. On Hypotension, however, worst-group AUROC (0.737 vs 0.785) and AUPRC (0.565 vs 0.601) fall.

\textbf{Temporally coupled sampling} is the main source of realistic temporal structure on the clinical datasets. With independent sampling from the same trained networks, TAE doubles on Sepsis (0.183 vs 0.089) and eICU (0.075 vs 0.039), and the lag-1 autocorrelation error roughly triples. The marginal distributions are unchanged. The effect is small on Hypotension and Stocks. On Energy, independent sampling gives a lower TAE (0.052 vs 0.067), which suggests that $\rho = 0.9$ over-correlates its sequences. Because this variant changes only the sampling, it isolates the effect of temporal structure on downstream utility. On Sepsis, independent sampling lowers AUROC from 0.742 to 0.675 in all five runs, which accounts for most of TACTdiff's advantage over TimeDiff (0.633). On Hypotension, where coupling changes the temporal structure little, AUROC does not change beyond the run-to-run variation (0.810 vs 0.798). The same holds on eICU (0.736 vs 0.725 $\pm$ 0.040).

\textbf{Frequency-domain standardisation} adds temporal structure beyond the sampler. Removing it as well raises the lag-1 autocorrelation error on all five datasets (for example, Sepsis 0.442 vs 0.317 without coupled sampling alone), and eICU deaths again almost disappear (0.3\%). It comes at a cost in the marginal distributions. Without it, the Wasserstein distance is lower on four of five datasets (equal on Stocks; Energy 0.012 vs 0.024), and TAE is lower on Hypotension and Stocks. Downstream AUROC does not fall further on Sepsis (0.679). It is higher on Hypotension (0.821 vs 0.798), where this variant also over-generates the outcome (0.304 vs 0.233; real 0.218). On eICU it is lower (0.686), but within the run-to-run variation. The full model has the best predictive score on all five datasets. Membership-inference AUROC stays at chance level (0.50--0.52) for every variant on the clinical datasets.

\begin{table*}[]
\centering
\caption{Ablation of TACTdiff (mean over 5 runs; AUROC: mean $\pm$ std). Each variant removes components of the full model (see text). Wass.\ = Wasserstein distance; TAE = temporal autocorrelation error; Lag-1 = mean absolute error of lag-1 autocorrelations (continuous features); Pred.\ = predictive score; AUROC = TSTR utility of the GRU classifier, clinical datasets only. Lower is better except for AUROC. Bold = best variant per dataset and column. Stocks and Energy have only continuous features, so the type-aware variant does not apply. Results show that the full model has the best predictive score on all five datasets, and that removing coupled sampling, or also frequency standardisation, raises the lag-1 error on the clinical datasets.}
\label{tab:ablation}
\footnotesize
\setlength{\tabcolsep}{4pt}
\resizebox{\textwidth}{!}{%
\begin{tabular}{llcccccc}
\toprule
Dataset & Variant & Wass.\,$\downarrow$ & KS\,$\downarrow$ & TAE\,$\downarrow$ & Lag-1\,$\downarrow$ & Pred.\,$\downarrow$ & AUROC\,$\uparrow$ \\
\midrule
\multirow{4}{*}{Sepsis} & Full TACTdiff & 0.073 & 0.084 & \textbf{0.089} & \textbf{0.094} & \textbf{0.335} & \textbf{0.742 $\pm$ 0.012} \\
 & w/o type-aware decoding & 0.080 & 0.091 & 0.096 & 0.112 & 0.362 & 0.725 $\pm$ 0.029 \\
 & w/o coupled sampling & 0.073 & 0.083 & 0.183 & 0.317 & 0.420 & 0.675 $\pm$ 0.013 \\
 & w/o coupled sampling or frequency standardisation & \textbf{0.064} & \textbf{0.082} & 0.218 & 0.442 & 0.473 & 0.679 $\pm$ 0.016 \\
\midrule
\multirow{4}{*}{Hypo} & Full TACTdiff & 0.228 & 0.304 & 0.082 & 0.064 & \textbf{0.160} & 0.798 $\pm$ 0.020 \\
 & w/o type-aware decoding & \textbf{0.192} & 0.323 & 0.090 & \textbf{0.061} & 0.325 & 0.797 $\pm$ 0.016 \\
 & w/o coupled sampling & 0.225 & 0.304 & 0.088 & 0.076 & 0.165 & 0.810 $\pm$ 0.024 \\
 & w/o coupled sampling or frequency standardisation & 0.217 & \textbf{0.300} & \textbf{0.080} & 0.167 & 0.198 & \textbf{0.821 $\pm$ 0.008} \\
\midrule
\multirow{4}{*}{eICU} & Full TACTdiff & 0.122 & 0.335 & \textbf{0.039} & \textbf{0.059} & \textbf{0.207} & 0.725 $\pm$ 0.040 \\
 & w/o type-aware decoding & 0.110 & 0.354 & 0.047 & 0.070 & 0.233 & \textbf{0.739 $\pm$ 0.066} \\
 & w/o coupled sampling & 0.121 & 0.336 & 0.075 & 0.174 & 0.212 & 0.736 $\pm$ 0.044 \\
 & w/o coupled sampling or frequency standardisation & \textbf{0.094} & \textbf{0.328} & 0.116 & 0.311 & 0.248 & 0.686 $\pm$ 0.079 \\
\midrule
\multirow{3}{*}{Stocks} & Full TACTdiff & \textbf{0.009} & 0.028 & 0.021 & \textbf{0.010} & \textbf{1.123} & --- \\
 & w/o coupled sampling & 0.010 & 0.027 & 0.022 & 0.011 & 1.214 & --- \\
 & w/o coupled sampling or frequency standardisation & \textbf{0.009} & \textbf{0.025} & \textbf{0.018} & 0.035 & 1.188 & --- \\
\midrule
\multirow{3}{*}{Energy} & Full TACTdiff & 0.024 & 0.104 & 0.067 & 0.074 & \textbf{0.186} & --- \\
 & w/o coupled sampling & 0.024 & 0.104 & \textbf{0.052} & \textbf{0.057} & 0.255 & --- \\
 & w/o coupled sampling or frequency standardisation & \textbf{0.012} & \textbf{0.076} & 0.063 & 0.089 & 0.265 & --- \\
\bottomrule
\end{tabular}}
\end{table*}

\section*{Appendix D: Data Preparation}

All generators are trained on the same prepared arrays, produced by a single preprocessing pipeline. Table~\ref{tab:dataset_overview} summarises the five datasets. Tables~\ref{tab:variables_sepsis} and \ref{tab:variables_hypo_eicu} list the variables of each clinical cohort and how each is represented.

\begin{table}[!tbp]
\centering
\caption{Dataset summary. Records = patient-timesteps for the clinical datasets and sliding windows for Stocks and Energy. Features are counted as continuous / binary / ordinal, excluding the group variable. Imbalance ratio = majority : minority demographic group.}
\label{tab:dataset_overview}
\footnotesize
\begin{tabular}{lcccc}
\toprule
Dataset & No. of & No. of Features & Seq. & Imbalance \\
 & Records & \footnotesize{(cont/bin/ord)} & Len. & Ratio \\
\midrule
Sepsis & \hphantom{1}63,240 & 41 / 7 / 3 & 15 & 8.09 : 1 \\
Hypo   & 160,464            & 13 / 2 / 0 & 48 & 7.46 : 1 \\
eICU   & \hphantom{1}92,352 & 13 / 2 / 1 & 16 & 2.55 : 1 \\
\midrule
Stocks & \hphantom{11}5,372 & \hphantom{0}5 / 0 / 0 & 24 & \hphantom{0.00 : }— \\
Energy & \hphantom{1}19,712 & 28 / 0 / 0 & 24 & \hphantom{0.00 : }— \\
\bottomrule
\end{tabular}
\end{table}

\textbf{Cohorts.} The Sepsis cohort is derived from the MIMIC-III sepsis cohort of Komorowski et al. It contains 4,216 patients with 15 four-hourly timesteps (60 hours), and its outcome is 90-day mortality. The Hypotension cohort is extracted from MIMIC-III following Marchesi et al. and contains 3,343 patients with 48 hourly timesteps. Its outcome is whether the patient ever receives vasopressors, so the vasopressor indicator and dose are excluded from the classifier inputs in all outcome-based evaluations. The eICU cohort contains the 5,772 patients with at least four hours of monitoring after unit admission. Readings in the first four hours are averaged into 15-minute bins (16 timesteps), and bins without readings are filled forward and then backward, within the same patient only. Its outcome is death in the ICU unit (110 deaths, 1.9\%). The two MIMIC-III cohorts keep the time resolution and imputation of their source extraction pipelines.

\textbf{Transformations.} Physiologically implausible values are clipped to fixed bounds rather than removed, so that every patient keeps a complete sequence. Right-skewed, non-negative variables are log-transformed ($\log(1+x)$), and all continuous variables are then z-scored with training-set statistics. Patient-level (static) variables are standardised using one value per patient. Heavily zero-inflated variables are each represented by a binary indicator and a log-transformed, z-scored magnitude fitted on the non-zero training values. These are 4-hourly fluid input and output and maximum vasopressor dose on Sepsis, and vasopressors and fluid boluses on Hypotension. Ordinal scores (Elixhauser, SOFA, SIRS) and eICU's time index are kept as integers, and ethnicity is kept unchanged as the conditioning variable.

\textbf{Splits and groups.} Each clinical cohort is split by patient, never by row, into 80\% training and 20\% test patients (Sepsis 3,373/843, Hypotension 2,674/669, eICU 4,618/1,154). The 519 patients shared by the two MIMIC-III cohorts are assigned to the same partition in both. For fairness and bias mitigation, the majority group is White patients in MIMIC-III and Caucasian patients in eICU. The minority group is all other patients, including those of unknown ethnicity. Stocks and Energy are cut into sliding windows of 24 timesteps and split chronologically.

\textbf{Stocks and Energy.} Stocks contains the daily open, high, low and close prices and trading volume of Google stock (5 features). Energy contains appliance and lighting energy use, indoor temperature and humidity in nine rooms, outdoor weather (temperature, pressure, humidity, wind speed, visibility, dew point) and two random variables included in the source data (28 features). All features are continuous and are used as in the source datasets.

\begin{table*}[!tbp]
\centering
\caption{Variables of the Sepsis cohort (4-hourly, 49 variables; 52 columns once zero-inflated variables are split). Type: C = continuous, z-scored; L = continuous, $\log(1+x)$ then z-scored; Z = zero-inflated, represented by a binary indicator and a log-transformed, z-scored magnitude; B = binary; O = ordinal; G = group variable. Ethnicity is coded as White vs other.}
\label{tab:variables_sepsis}
\footnotesize
\setlength{\tabcolsep}{4pt}
\begin{tabular}{lc@{\hspace{18pt}}lc}
\toprule
\multicolumn{4}{c}{Sepsis} \\
\cmidrule{1-4}
Variable & Type & Variable & Type \\
\midrule
Age & C & Total CO$_2$ & C \\
Sex & B & AST & L \\
Ethnicity & G & ALT & L \\
Elixhauser comorbidity index & O & Total bilirubin & L \\
ICU readmission & B & Albumin & C \\
90-day mortality & B & Haemoglobin & C \\
Weight & C & White blood cell count & L \\
Glasgow Coma Scale & C & Platelet count & L \\
Heart rate & C & PTT & L \\
Systolic blood pressure & C & PT & L \\
Diastolic blood pressure & C & INR & L \\
Respiratory rate & C & Arterial pH & C \\
SpO$_2$ & C & PaO$_2$ & L \\
Temperature & C & PaCO$_2$ & C \\
FiO$_2$ & C & Arterial base excess & C \\
Potassium & C & Arterial lactate & L \\
Sodium & C & Bicarbonate & C \\
Chloride & C & Mechanical ventilation & B \\
Glucose & L & Maximum vasopressor dose & Z \\
Blood urea nitrogen & L & IV fluid input, 4-hourly & Z \\
Creatinine & L & IV fluid input, cumulative & L \\
Magnesium & C & Fluid output, 4-hourly & Z \\
Calcium (total) & C & Fluid output, cumulative & L \\
Ionised calcium & C & SOFA score & O \\
& & SIRS criteria & O \\
\bottomrule
\end{tabular}
\end{table*}

\begin{table*}[!tbp]
\centering
\caption{Variables of the Hypotension (hourly, 14 variables) and eICU (15-minute bins, 17 variables) cohorts. Type: C = continuous, z-scored; L = continuous, $\log(1+x)$ then z-scored; Z = zero-inflated, represented by a binary indicator and a log-transformed, z-scored magnitude; B = binary; O = ordinal; G = group variable. Ethnicity is coded as White vs other in Hypotension, whereas in eICU it has six codes (Caucasian, African American, Hispanic, Asian, Native American, unknown), grouped as Caucasian vs other.}
\label{tab:variables_hypo_eicu}
\footnotesize
\setlength{\tabcolsep}{4pt}
\begin{tabular}{lc@{\hspace{18pt}}lc}
\toprule
\multicolumn{2}{c}{Hypotension} & \multicolumn{2}{c}{eICU} \\
\cmidrule(r{12pt}){1-2}\cmidrule(l){3-4}
Variable & Type & Variable & Type \\
\midrule
Ethnicity & G & Time index (15-min bin) & O \\
Mean arterial pressure & C & Age & C \\
Systolic blood pressure & C & Sex & B \\
Diastolic blood pressure & C & Ethnicity & G \\
FiO$_2$ & C & Admission weight & C \\
Glasgow Coma Scale & C & Heart rate & C \\
Urine output & L & Systolic blood pressure (invasive) & C \\
ALT & L & Diastolic blood pressure (invasive) & C \\
AST & L & Mean arterial pressure & C \\
Lactate & L & SpO$_2$ & C \\
PO$_2$ & L & Respiratory rate & C \\
Serum creatinine & L & Temperature & C \\
Vasopressor dose & Z & FiO$_2$ & C \\
Fluid boluses & Z & Glasgow Coma Scale & C \\
 & & Glucose & L \\
 & & pH & C \\
 & & ICU mortality & B \\
\bottomrule
\end{tabular}
\end{table*}

\section*{Appendix E: Implementation Details}

\subsubsection*{Preprocessing: Gaussian Copula}

Continuous features are often skewed or heavy-tailed. Before training, each continuous feature $f \in F_c$ is mapped to a standard Gaussian marginal through its empirical cumulative distribution function $\hat{F}_f$:
\begin{align}
u_{t,f} &= \hat{F}_f(x_{t,f}), \\
\tilde{z}_{t,f} &= \Phi^{-1}(u_{t,f}),
\end{align}
where $\Phi^{-1}$ is the inverse standard normal CDF. This preserves each feature's rank structure. The continuous features are then jointly decorrelated. We compute the empirical correlation matrix $\hat{\Sigma}$ of $\{\tilde{z}_{t,f}\}_{f \in F_c}$ and its Cholesky factor $L$, with $\hat{\Sigma} = LL^\top$, and set
\begin{equation}
z_t = L^{-1}\tilde{z}_t,
\end{equation}
so that $z_t$ is approximately i.i.d.\ $\mathcal{N}(0, I)$ jointly across continuous features, not only marginally. After generation, the full inverse transformation (un-whitening with $L$, inverse-normal CDF, inverse empirical CDF) restores each feature's original scale and the correlations between features. Binary, nominal and ordinal features are not transformed.

\subsubsection*{Type-Aware Probabilistic Autoencoder}

A BiLSTM encoder $E_\phi$ maps each sequence to a latent trajectory $Z = E_\phi(X) \in \mathbb{R}^{N \times T \times D}$. The encoder has two layers and a learned positional encoding, with latent dimension $D = 64$. The decoder first restores temporal context with a symmetric BiLSTM and a residual connection,
\begin{equation}
Z' = Z + W_d\, \mathrm{LayerNorm}(\mathrm{BiLSTM}(Z)).
\end{equation}
A per-timestep multilayer perceptron then produces a shared hidden state $h_t$, which feeds three type-specific output heads.

\textbf{Continuous variables.} A feature-attention mixture density network first applies self-attention across features at each timestep, with four attention heads. Each continuous feature's distribution therefore depends on the values of the others. The network then predicts a $K$-component Gaussian mixture, with $K = 3$:
\begin{equation}
\begin{split}
p(x_{t,f} \mid h_t) = \sum_{k=1}^{K} \pi_{t,f,k}\, \mathcal{N}(x_{t,f} \mid \mu_{t,f,k}, \sigma_{t,f,k}^2),
\qquad \sum_{k=1}^{K}\pi_{t,f,k} = 1,\ \pi_{t,f,k} \geq 0.
\end{split}
\end{equation}
Its loss is the mixture negative log-likelihood,
\begin{equation}
\mathcal{L}_{\text{cont}} = -\frac{1}{NT|F_c|}
\sum_{i,t,f} \log \left(\sum_{k=1}^{K} \pi^{(i)}_{t,f,k}\, \mathcal{N}\!\left(x^{(i)}_{t,f} \mid \mu^{(i)}_{t,f,k}, \sigma^{(i)}_{t,f,k}\right)\right).
\end{equation}

\textbf{Ordinal variables.} Ordinal severity scores, such as the Sequential Organ Failure Assessment (SOFA) and Systemic Inflammatory Response Syndrome (SIRS) scores, are modelled with a cumulative-logit (proportional-odds) head. For each ordinal feature $o \in F_o$ with $C_o$ ordered classes, a linear predictor $\eta_{t,o}$ is combined with strictly ordered thresholds $\theta_{o,1} < \dots < \theta_{o,C_o-1}$. This gives the cumulative class probabilities
\begin{equation}
P(x_{t,o} \leq c \mid h_t) = \sigma(\theta_{o,c} - \eta_{t,o}).
\end{equation}
Per-class probabilities are obtained by differencing. The ordinal loss $\mathcal{L}_{\text{ord}}$ is the corresponding negative log-likelihood, averaged over $N$, $T$ and $F_o$.

\textbf{Binary variables.} For $f \in F_b$, logits $\ell_{t,f}$ are predicted and optimised with binary cross-entropy,
\begin{equation}
\begin{split}
\mathcal{L}_{\text{bin}} = -\frac{1}{NT|F_b|}\sum_{i,t,f}\bigl[x^{(i)}_{t,f}\log\sigma(\ell^{(i)}_{t,f}) + (1-x^{(i)}_{t,f})\log(1-\sigma(\ell^{(i)}_{t,f}))\bigr].
\end{split}
\end{equation}

\textbf{Categorical (nominal) variables.} For group $g$ with $C_g$ categories, logits $\ell_{t,g} \in \mathbb{R}^{C_g}$ are optimised with cross-entropy,
\begin{equation}
\mathcal{L}_{\text{cat}} = -\frac{1}{NT}\sum_{i,t,g}\sum_{c=1}^{C_g} x^{(i)}_{t,g,c}\log\left(\frac{e^{\ell^{(i)}_{t,g,c}}}{\sum_{c'} e^{\ell^{(i)}_{t,g,c'}}}\right).
\end{equation}

The autoencoder is trained on the sum of the four reconstruction losses,
\begin{equation}
\mathcal{L}_{\text{AE}} = \mathcal{L}_{\text{cont}} + \mathcal{L}_{\text{bin}} + \mathcal{L}_{\text{cat}} + \mathcal{L}_{\text{ord}}.
\end{equation}

\subsubsection*{Frequency-Domain Latent Standardisation}

Before diffusion, each latent trajectory is standardised in the frequency domain. For every latent channel $d$, we apply the orthonormal discrete cosine transform (DCT-II) $C \in \mathbb{R}^{T \times T}$ along the time axis, $c_{\cdot,d} = C\, z_{\cdot,d}$. Each (frequency, channel) coefficient is then standardised by its mean and standard deviation over the training latents,
\begin{equation}
\tilde{c}_{k,d} = \frac{c_{k,d} - \mu_{k,d}}{\sigma_{k,d}}.
\end{equation}
The mapping is linear, fitted on the training latents only, and inverted exactly after sampling. With a per-channel standardisation, the diffusion model would treat slow and fast temporal components of the latent as equally important. Its residual errors would then be white across time, which flattens the autocorrelation of generated sequences. In the frequency domain, residual errors are mapped back with the real data's spectrum. High-frequency noise is therefore shrunk by the small real high-frequency variance.

\subsubsection*{Latent Denoising Diffusion Model}

A transformer denoiser $f_\theta$ is trained to reverse a Gaussian diffusion process applied to the standardised latents $x_0 = \tilde{c}$. Writing $s \in \{1,\dots,S\}$ for the diffusion step ($S = 1{,}000$), the forward process is
\begin{equation}
\begin{split}
q(x_s \mid x_0) = \mathcal{N}\!\left(x_s;\ \sqrt{\bar\alpha_s}\, x_0,\ (1-\bar\alpha_s) I\right),
\qquad \bar\alpha_s = \prod_{i=1}^{s}(1-\beta_i),
\end{split}
\end{equation}
for a linear variance schedule $\{\beta_i\}$. The denoiser is a six-layer transformer with eight attention heads and a learned positional encoding. Given the noised latent $x_s$ and the conditioning label $c$, it predicts the velocity $v = \sqrt{\bar\alpha_s}\,\epsilon - \sqrt{1-\bar\alpha_s}\,x_0$, a combination of the added noise and the clean latent. It is trained with a weighted mean-squared error,
\begin{equation}
\begin{split}
\mathcal{L}_{\text{diff}} = \mathbb{E}\Big[\sum_{k,d} w_{k,d}\,\big(v_{k,d} - f_\theta(x_s, s, c)_{k,d}\big)^2\Big],
\qquad w_{k,d} \propto \left(\sigma_{k,d}^2\right)^{\gamma},
\end{split}
\end{equation}
where the weights emphasise the frequency components that carry most of the real variance ($\gamma = 0.5$). The diffusion model is trained with learning rate $2\times10^{-4}$ (warm-up over 1,000 steps, then cosine decay) for up to 1,500 epochs, with early stopping. An exponential moving average of the denoiser weights (decay 0.999) is used for sampling.

\subsubsection*{Conditional Generation via Classifier-Free Guidance}

A sinusoidal embedding of $s$ and a learned embedding of the conditioning label $c$ are summed. The sum modulates every transformer block through adaptive layer normalisation (per-channel scale and shift) with zero-initialised residual gates (adaLN-Zero). The conditioning signal therefore reaches every layer rather than only the input. The label embedding is a learned table over class labels $c \in \{1,\dots,M\}$, with a reserved null token $\emptyset$. During training, $c$ is replaced with $\emptyset$ with probability $p_{\text{drop}} = 0.1$, so that $f_\theta$ learns both a conditional and an unconditional model. At generation time, the two predictions can be combined,
\begin{equation}
\hat v_w = f_\theta(x_s, s, \emptyset) + w\left(f_\theta(x_s, s, c) - f_\theta(x_s, s, \emptyset)\right),
\end{equation}
where the guidance scale $w$ controls conditioning strength. We use $w = 1$, which is plain conditional generation. Full-population generation samples $c$ to match the real group composition. Minority-only generation fixes $c$ to the under-represented group, with the same trained model.

\subsubsection*{Sampling and Generation-Time Consistency}

Latents are sampled with the deterministic DDIM update ($\eta = 0$, 1,000 steps), without clipping the predicted latents. They are then mapped back through the inverse standardisation and decoded. Continuous features are drawn from their Gaussian mixtures, ordinal features from the cumulative-logit model, and binary and nominal features from their categorical distributions.

To keep sampled trajectories temporally coherent, the mixture component of each continuous feature is chosen with temporally correlated draws. A first-order autoregressive (AR(1)) Gaussian sequence with lag-1 correlation $\rho = 0.9$ is mapped to uniform variates, and the component is chosen by inverse CDF over $\pi_{t,f}$. Each timestep's component probabilities are unchanged. However, consecutive timesteps keep the same component when $\pi_{t,f}$ is stable, instead of switching at random. The within-component noise is drawn from an AR(1) process with the same correlation.

The value $\rho = 0.9$ was chosen in a development diagnostic on the Hypotension training data, with an earlier version of the model. Of the values tested (0, 0.3, 0.6 and 0.9), it brought the lag-1 autocorrelation of generated sequences closest to that of the real training data (0.73 vs 0.83, against 0.18 with independent noise). The same value was then used for the mixture-component draws and for all datasets, without further tuning and without using test data.

Finally, structural rules of the real data are enforced on the decoded output. Patient-level attributes (such as age, sex and the outcome) are held constant within each patient. Binary treatment indicators and their doses are made consistent, and time-index columns are set to the timestep. Continuous outputs are then mapped back to their original scale via the inverse copula transform.

\subsubsection*{Downstream Classifier}

Utility, fairness and bias mitigation use the same classifier: a single-layer GRU with 64 hidden units. Its last hidden state passes through dropout ($p = 0.2$) to a linear output. The input is each patient's full sequence of features, excluding the outcome and, on Hypotension, the vasopressor indicator and dose. Features are standardised with the training set's mean and standard deviation and clipped to $\pm 10$. The loss is binary cross-entropy, with the positive class weighted by the ratio of negative to positive training patients. Training uses Adam (learning rate $10^{-3}$, weight decay $10^{-4}$, batch size 256) for up to 60 epochs. It stops early (patience 8) on the AUROC of a stratified 15\% validation split of the training set, and the test set is never used for training or model selection. The classifier is seeded with the run's seed and uses the same settings for every method and dataset, without tuning.

\end{document}